\pdfoutput=1
\documentclass[10pt]{article}

\usepackage[T1]{fontenc}
\usepackage[utf8]{inputenc}
\usepackage{times}
\usepackage{amsmath,amssymb,amsthm,bm}
\usepackage{dspruce_arxiv}
\usepackage{microtype}
\usepackage{booktabs}
\usepackage{array}
\usepackage{placeins}
\usepackage{multirow}
\usepackage{graphicx}
\usepackage{algorithm}
\usepackage{algorithmic}
\usepackage[hyperfootnotes=false]{hyperref}
\hypersetup{colorlinks=true,linkcolor=DSpruceBlue,citecolor=DSpruceBlue,urlcolor=DSpruceBlue}

\newtheorem{proposition}{Proposition}
\newtheorem{lemma}{Lemma}

\newcommand{\R}{\mathbb{R}}
\newcommand{\KL}{\mathrm{KL}}
\newcommand{\topM}{\operatorname{top}_M}
\newcommand{\argmax}{\operatorname*{arg\,max}}
\newcommand{\lse}{\operatorname{lse}}
\newcommand{\xh}{\hat{x}}
\newcommand{\one}{\mathbf{1}}
\newcommand{\zero}{\mathbf{0}}
\newcommand{\dspruce}{DSpruce}

\title{DSpruce: Shortlist-Restricted Serial Correction for\\Parallel Block Speculative Decoding}

\author{%
  \textbf{Shiyu Nagao}\textsuperscript{*} \qquad \textbf{Akihiro Inokuchi}\textsuperscript{\dag} \\[3pt]
  {\small School of Engineering, Kwansei Gakuin University}%
}
\githublink{https://github.com/Piyo-fluck/DSpruce}{DSpruce}
\hflink{https://huggingface.co/collections/pyflck/dspruce}{DSpruce}

\begin{document}

\maketitle
\begingroup
\renewcommand\thefootnote{}%
\footnotetext{\textsuperscript{*}\,Corresponding author: \texttt{shiyunagao@gmail.com}}%
\footnotetext{\textsuperscript{\dag}\,\texttt{inokuchi@kwansei.ac.jp}}%
\endgroup

\begin{abstract}
Parallel block drafters accelerate speculative decoding by predicting an entire block of future tokens in one forward pass.
However, they predict each position without knowing which tokens were chosen at earlier positions, causing drafted tokens to conflict with one another and fail verification early.
Existing sequential heads restore these token-to-token dependencies after the parallel pass, but they either project across the full vocabulary at a cost proportional to vocabulary size or renormalize probabilities within a small candidate set while discarding all remaining tokens.
To resolve this trade-off, we introduce \textbf{\dspruce{}}, a speculative decoding framework with shortlist-restricted serial correction.
\dspruce{} attaches a small recurrent head to a parallel drafter and updates scores only for the top-$M$ candidate tokens while leaving all other scores unchanged.
Because the remaining scores do not change, \dspruce{} precomputes their maximum and normalization sum once in parallel, preserving the full-vocabulary distribution at a per-step cost independent of vocabulary size.
Sharing this single parallel pass across branches, \dspruce{} advances only its recurrent state along each branch to build conditional draft trees without retraining.
Across eight benchmarks on Qwen3-4B, Qwen3-8B, and Qwen3.5-4B, \dspruce{} reaches a mean acceptance length above 12 tokens at $N{=}256$ ($2.0\times$ DFlash and $1.2\times$ MFD) and accelerates autoregressive decoding by up to $11.4\times$ in Transformers ($1.6\times$ MFD and $1.8\times$ DARTree), $7.2\times$ in vLLM ($1.6\times$ DFlash), and $6.5\times$ in SGLang ($1.1\times$ MFD and $1.6\times$ DFlash).
\end{abstract}

\vspace{4pt}
\begin{center}
\captionsetup{hypcap=false}
\includegraphics[width=\textwidth]{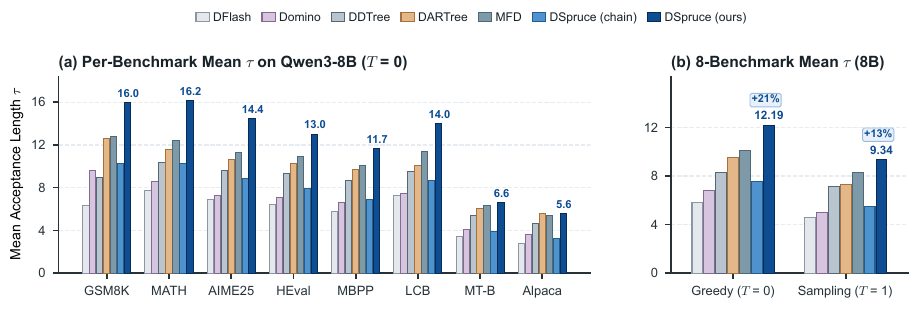}
\captionof{figure}{Mean acceptance length $\tau$ (tokens committed per verification round) on \textbf{Qwen3-8B} across eight reasoning, coding, and dialogue benchmarks (non-thinking mode, max 2048 tokens; tree budget $N=256$, official $N=64$ for DARTree). (a)~Per-benchmark $\tau$ under greedy decoding ($T=0$). (b)~Eight-benchmark mean $\tau$ at temperatures $T=0$ and $T=1$; badges report \dspruce{}'s gain over MFD. Longer acceptance translates into end-to-end speedups of up to $11.41\times$ over autoregressive decoding ($1.6\times$ MFD and $1.8\times$ DARTree in Transformers; $1.6\times$ DFlash in vLLM; $1.1\times$--$1.6\times$ MFD and DFlash in SGLang).}
\label{fig:hero}
\end{center}

\clearpage
\section{Introduction}
\label{sec:intro}

Autoregressive (AR) decoding in large language models reads the full model weights and key--value (KV) cache to emit each token, leaving GPU compute underutilized at small batch sizes.
To alleviate this memory-bandwidth bottleneck, speculative decoding \citep{leviathan2023fast,chen2023accelerating} uses a lightweight auxiliary model, the \emph{drafter}, to propose candidate future tokens that the \emph{target model} verifies in a single forward pass, either as a single sequence in \emph{chain drafting} or as branching candidates in \emph{tree drafting} \citep{miao2024specinfer}, while preserving the exact target output distribution.

High end-to-end speedup requires both low drafting latency and long accepted prefixes.
Autoregressive drafters such as EAGLE-3 \citep{li2025eagle3} run a separate forward pass per drafted token, whereas parallel block drafters exemplified by DFlash \citep{chen2026dflash} predict $K$ future positions after a committed prefix $x_{\le a}$ in one forward pass.
However, whereas the true target joint distribution $p(x_{a+1:a+K}\mid x_{\le a})=\prod_{j=1}^K p(x_{a+j}\mid x_{\le a},x_{a+1:a+j-1})$ conditions position $j$ on the tokens chosen earlier in the same block, a parallel block drafter emits base logits $b_1,\dots,b_K\in\R^V$ across vocabulary size $V$ simultaneously and factorizes its proposal as independent marginals:
\begin{equation}
q_{\mathrm{P}}(\xh_{1:K}\mid x_{\le a}) = \prod_{j=1}^{K} q^{\mathrm{base}}_j(\xh_j\mid x_{\le a}), \qquad q^{\mathrm{base}}_j = \mathrm{softmax}(b_j).
\label{eq:intro-par}
\end{equation}
Because earlier selections $\xh_{1:j-1}$ do not inform position $j$, contexts with multiple plausible continuations can mix tokens across incompatible modes, causing early rejection both in chains and in trees built from independent marginals \citep{ringel2026ddtree,huang2026mfd}.

To restore intra-block coherence, recent work attaches a serial correction head atop a parallel backbone to incorporate $\xh_{1:j-1}$ sequentially into conditional distributions $q_j(\cdot\mid x_{\le a},\xh_{1:j-1})$ \citep{huang2026domino,cheng2026dspark,oda2026weaver,li2026dartree}.
Existing learned heads, however, face a trade-off between per-step cost and vocabulary coverage.
Full-vocabulary heads such as Domino \citep{huang2026domino} and DSpark \citep{cheng2026dspark} summarize drafted tokens in an $r$-dimensional hidden state and project corrections across all $V$ tokens at every step; each step requires an $O(Vr)$ matrix-vector product \citep{qiang2026weights}, and in tree drafting this cost scales with the number of expanded parent nodes \citep{zhou2026treespark}.
Conversely, top-$k$ rescoring heads \citep{incoai2026dflash2,rusanovsky2026lilicorr,oda2026weaver,li2026dartree} eliminate $V$-dependence by renormalizing within a shortlist of top-$k$ candidates and setting all remaining probabilities to zero.
Methods trained purely on truncated top-$k$ distributions cannot evaluate a full-vocabulary loss when the target token falls outside those $k$ candidates or recover the base drafter under zero correction, and even when full-vocabulary heads are truncated to top-$k$ at inference \citep{li2026dartree}, discarding tail probability mass at high-entropy positions distorts cumulative branch scores during tree search \citep{zheng2026dforktree}.

To resolve this trade-off, we propose \textbf{\dspruce{}}, a parallel block speculative decoding framework with shortlist-restricted serial correction.
\dspruce{} connects a gated recurrent head of state dimension $r$ onto a parallel block backbone and applies logit corrections $\Delta_j$ exclusively to the shortlist $\mathcal{S}_j$ of top-$M$ base-logit candidates ($M\ll V$) while leaving all off-shortlist logits unmodified:
\begin{equation}
q_j(v\mid x_{\le a},\xh_{1:j-1}) \propto \exp\bigl(b_j(v)+\Delta_j(v)\bigr), \qquad \Delta_j(v)=0 \;\; (v\notin\mathcal{S}_j).
\label{eq:intro-ccr}
\end{equation}
Because off-shortlist logits remain intact, $q_j$ defines a valid distribution over the entire vocabulary, supporting standard full-vocabulary distillation and exact initialization from the pretrained parallel drafter at $\Delta_j=0$.
Moreover, precomputing the off-shortlist maximum and log-sum-exp once in parallel reduces exact full-vocabulary argmax selection and log-probability evaluation to $O(Mr)$ per sequential step.
In tree drafting, \dspruce{} shares the single parallel backbone output and precomputed tail statistics across all branches, advancing only the state $s_j\in\R^r$ along each branch to construct history-conditioned draft trees from the exact same chain-trained weights without retraining (Figure~\ref{fig:hero}).

Our main contributions are as follows:
\begin{itemize}
\item We propose a shortlist-restricted serial correction head for \dspruce{} that, unlike prior $O(Vr)$ full-vocabulary heads and truncated top-$k$ rescorers, computes an exact full-vocabulary distribution in $O(Mr)$ per-step complexity independent of $V$ via parallel off-shortlist precomputation (Sections~\ref{sec:resolver} and~\ref{sec:fast}).
\item We develop a single-pass conditional tree drafting and verification method in \dspruce{} that shares the parallel backbone pass and tail precomputation across branches without retraining, and prove lossless target distribution invariance at any temperature $T\ge 0$ (Section~\ref{sec:tree}).
\item We empirically demonstrate that, across Qwen3-4B, Qwen3-8B, and thinking-mode Qwen3.5-4B on eight benchmarks, \dspruce{} achieves a mean acceptance length above 12 tokens per round at $N{=}256$ ($2.0\times$ DFlash and $1.2\times$ MFD; Figure~\ref{fig:hero}) and accelerates autoregressive decoding by up to $11.41\times$ in Transformers ($1.6\times$ MFD and $1.8\times$ DARTree), $7.15\times$ in vLLM ($1.6\times$ DFlash and $2.8\times$ EAGLE-3), and $6.53\times$ in SGLang ($1.1\times$ MFD and $1.6\times$ DFlash) (Section~\ref{sec:frozen}).
\end{itemize}

\section{Related Work}
\label{sec:related}

\paragraph{Parallel block drafting and serial correction.}
Following speculative decoding with standalone draft models \citep{leviathan2023fast,chen2023accelerating}, lightweight heads were attached to target features via parallel heads in Medusa \citep{cai2024medusa} and MTP \citep{gloeckle2024mtp}, sequential heads in Hydra \citep{ankner2024hydra} and ReDrafter \citep{cheng2024redrafter}, or feature-level autoregression in EAGLE \citep{li2024eagle,li2025eagle3}.
To avoid repeating full drafter passes per token, DFlash \citep{chen2026dflash} injects multi-layer target context features into every draft layer and predicts an entire masked block in parallel.
To restore intra-block dependencies atop parallel backbones, Domino \citep{huang2026domino} and DSpark \citep{cheng2026dspark} apply full-vocabulary $O(Vr)$ low-rank corrections per step \citep{qiang2026weights}, whereas DFlash~2 \citep{incoai2026dflash2}, LiLiCorr \citep{rusanovsky2026lilicorr}, and CPA \citep{moradi2026cpa} rescore only top-$k$ candidates and discard off-shortlist mass.
\dspruce{} instead retains recurrent full-prefix conditioning while restricting corrections to top-$M$ candidates and keeping unmodified base logits outside $\mathcal{S}_j$, achieving both $O(Mr)$ updates and exact full-vocabulary normalization.

\paragraph{Tree verification over parallel block drafters.}
Tree verification \citep{miao2024specinfer} over parallel block drafters falls into three groups by conditioning history.
First, marginal tree methods build trees without branch token conditioning: DDTree \citep{ringel2026ddtree} searches products of DFlash marginals, BASTION \citep{oh2026bastion} and CaDDTree \citep{zhang2026caddtree} add cost-aware budget control, and MFD \citep{huang2026mfd} mixes multiple parallel mode heads to reduce mode mixing.
Second, short-history methods condition on one or two preceding tokens, including TreeFlash \citep{rheinboldt2026treeflash}, bigram or edge-scoring heads in UBTree \citep{liang2026ubtree}, Arbora \citep{wang2026arbora}, GRAFT \citep{ye2026graft}, and TAPS \citep{wang2026taps}, corpus $n$-gram statistics with a tail bucket in DForkTree \citep{zheng2026dforktree}, and $O(Vr)$ transition projections per parent in TreeSpark \citep{zhou2026treespark,zhao2026treespark}.
Third, full-history methods condition on the entire branch prefix: DARTree \citep{li2026dartree} and DominoTree \citep{lin2026dominotree} reuse full-vocabulary-trained Domino weights by truncating GRU rescoring to top-64 candidates at inference, and Weaver \citep{oda2026weaver} runs a causal Transformer over candidate-renormalized top-$k$ sets.
\dspruce{} aligns training and inference under top-$M$ correction with exact full-vocabulary normalization, constructing full-history trees in $O(Mr)$ per node without retraining.

\section{Preliminaries}
\label{sec:prelim}

\paragraph{Notation.}
Let $\mathcal{V}=\{1,\dots,V\}$ be the vocabulary of size $V$.
We write $x_{\le t}=(x_1,\dots,x_t)$ and $x_{<t}=(x_1,\dots,x_{t-1})$, and denote the target next-token distribution by $p(\cdot\mid x_{\le t})$, with temperature-scaled $p_T(v)\propto p(v)^{1/T}$ for $T>0$ and deterministic greedy argmax for $T=0$.
For $b\in\R^V$, $\topM(b)$ is the index set of its $M$ largest entries, $\lse(\{z_i\}_{i\in I})=\log\sum_{i\in I}e^{z_i}$, $\sigma$ is the elementwise sigmoid, $\odot$ is the Hadamard product, and $[\,\cdot\,;\,\cdot\,]$ denotes vertical concatenation.

\paragraph{Speculative decoding.}
We distinguish committed tokens $x$ from drafted candidates $\xh$.
At the start of a round, the last committed token $x_a$ of $x_{\le a}$ is the \emph{anchor}; because $x_a$ was emitted at the end of the previous round, the target KV cache currently holds $x_{<a}$.
In chain drafting, the drafter proposes $\xh_{1:K}$ and the target model evaluates $(x_a,\xh_1,\dots,\xh_K)$ in one causal pass, producing verification distributions $p_T(\cdot\mid x_{\le a},\xh_{<j})$ for $j=1,\dots,K$ and an extra distribution $p_T(\cdot\mid x_{\le a},\xh_{1:K})$ at the final slot $\xh_K$.
If the first mismatch against target selection occurs at position $j$, we accept $\xh_{1:j-1}$ and adopt the target selection at $j$; if all $K$ tokens match, $(x_{\le a},\xh_{1:K})$ is a valid prefix and we draw one \emph{bonus token} directly from $p_T(\cdot\mid x_{\le a},\xh_{1:K})$ without an extra pass.
Committing $n\in\{0,\dots,K\}$ drafted tokens plus one replacement or bonus token yields mean acceptance length $\tau=\mathbb{E}[n+1]$.

\paragraph{Tree verification.}
In tree verification \citep{miao2024specinfer}, $N$ draft nodes form a tree $\mathcal{T}$ rooted at $x_a$ (depth 0) and all $N+1$ tokens run in one target pass.
Assigning position $a+\mathrm{depth}(u)$ and an ancestor mask $A_{\mathrm{anc}}\in\{0,1\}^{(N+1)\times(N+1)}$ allows each node $u$ to attend only to $x_{<a}$ and its ancestors in $\mathcal{T}$, yielding $p_T(\cdot\mid x_{\le a},\mathrm{path}(u))$ for all nodes simultaneously.
Verification walks from the root along child tokens matching the target selections until no child matches, appending that node's target selection to finish the round.

\section{Proposed Method}
\label{sec:method}

\begin{figure}[t]
\centering
\includegraphics[width=\textwidth]{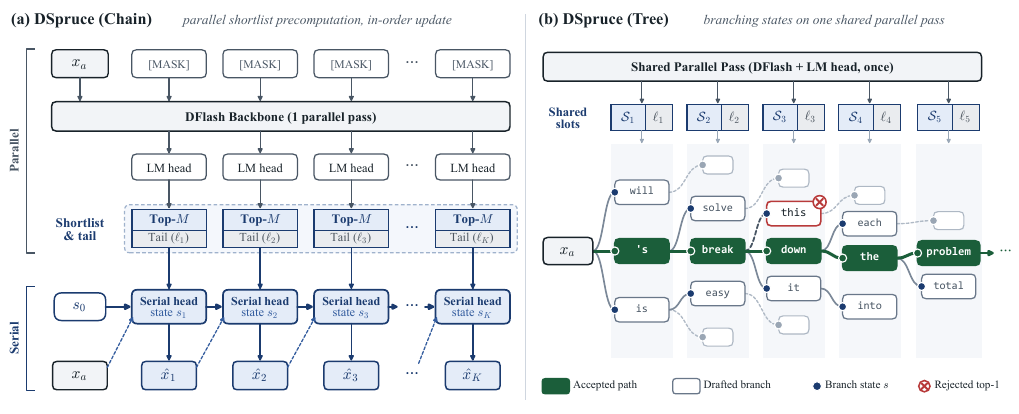}
\caption{Overview of \dspruce{}. (a)~In chain mode, \dspruce{} precomputes top-$M$ shortlists $\mathcal{S}_j$ and off-shortlist tail summaries $\ell_j$ in parallel across all $K$ slots, then updates recurrent states $s_j\in\R^r$ in order in $O(Mr)$ per step. (b)~In tree mode, \dspruce{} shares the same parallel slots across all branches while branching only $s\in\R^r$ per node (green: accepted GSM8K path from Table~\ref{tab:app-ex}).}
\label{fig:ccr}
\end{figure}

Our proposed framework, \textbf{\dspruce{}}, connects a shortlist-restricted serial correction head onto a parallel block backbone predicting $K$ positions simultaneously, supporting both single-branch chain drafting and conditional tree drafting from the exact same checkpoint without retraining.
Each tree-drafting round of \dspruce{} runs four stages (Figure~\ref{fig:ccr}): (1)~one parallel backbone pass to emit base logits $b_{1:K}$ (Section~\ref{sec:backbone}); (2)~parallel extraction of top-$M$ shortlists and off-shortlist statistics across all $K$ positions (Section~\ref{sec:fast}); (3)~beam expansion of recurrent states to select the top-$N$ conditional tree nodes (Section~\ref{sec:tree}); and (4)~single-pass target tree verification and KV compaction (Section~\ref{sec:tree}).

\subsection{Parallel Backbone and Base Logits}
\label{sec:backbone}
We adopt the lightweight Transformer backbone of DFlash \citep{chen2026dflash} (five layers conditioned on five target layers for Qwen3; six layers conditioned on eight target layers for Qwen3.5), which projects multi-layer target hidden states of $x_{<a}$ into compact KV context features injected at every draft layer.
Given input block $z_a=(x_a,\mathrm{MASK},\dots,\mathrm{MASK})$ of length $K+1$ (with $K=31$, block size 32), bidirectional in-block attention produces hidden states $u_j\in\R^d$ for $j=1,\dots,K$.
Sharing the frozen target output embedding $E_{\mathrm{out}}\in\R^{V\times d}$ yields base logits $b_j = E_{\mathrm{out}} u_j \in \R^V$.
Used directly as $\mathrm{softmax}(b_j)$, these marginals ignore earlier drafted tokens $\xh_{<j}$ within the block.

\subsection{Shortlist-Restricted Serial Correction Head}
\label{sec:resolver}
To condition position $j$ on the intra-block prefix $\xh_{1:j-1}$ missing from $b_j$, \dspruce{} attaches a gated recurrent head of state dimension $r=256$ that summarizes $\xh_{1:j-1}$ into $s_j\in\R^r$ and applies logit shifts only on $\mathcal{S}_j=\topM(b_j)$ ($M=128$).

Each token $v\in\mathcal{V}$ has a learnable code $c(v)\in\R^r$ RMS-normalized as $\bar c(v)=\sqrt r\,c(v)/\|c(v)\|_2$.
From $s_0=\zero\in\R^r$ and $\xh_0=x_a$, at step $j=1,\dots,K$ we concatenate $\bar c(\xh_{j-1})\in\R^r$ vertically with the projected hidden state $W_u u_j+\beta_u\in\R^r$ into $z_j\in\R^{2r}$ and update $s_j$:
\begin{align}
z_j &= \bigl[\bar c(\xh_{j-1})\,;\,W_u u_j+\beta_u\bigr] \in \R^{2r}, \label{eq:z}\\
\lambda_j &= \sigma(W_g z_j+\beta_g) \in (0,1)^r, \qquad
s_j = \lambda_j\odot s_{j-1}+(\one-\lambda_j)\odot\tanh(W_i z_j+\beta_i), \label{eq:state}
\end{align}
with projection parameters $W_u\in\R^{r\times d}$, $\beta_u\in\R^r$ and gate and update parameters $W_g, W_i\in\R^{r\times 2r}$, $\beta_g, \beta_i\in\R^r$.
With learnable matrix $U\in\R^{d\times r}$ and row $E_{\mathrm{out}}[v]\in\R^d$, the logit correction and proposal distribution are
\begin{equation}
\Delta_j(v) = \begin{cases}
\langle E_{\mathrm{out}}[v],\,U s_j\rangle & (v\in\mathcal{S}_j),\\
0 & (v\notin\mathcal{S}_j),
\end{cases}
\qquad
q_j(v\mid x_{\le a},\xh_{<j}) = \frac{\exp\bigl(b_j(v)+\Delta_j(v)\bigr)}{\sum_{w\in\mathcal{V}}\exp\bigl(b_j(w)+\Delta_j(w)\bigr)}.
\label{eq:corr}
\end{equation}
Equivalently, $q_j=\mathrm{softmax}(b_j+\Delta_j)$: because off-shortlist tokens $v\notin\mathcal{S}_j$ retain their original base logits $b_j(v)$ unchanged rather than being masked out, the support of $q_j$ is always the entire vocabulary $\mathcal{V}$ ($q_j(v)>0$ for all $v\in\mathcal{V}$).
Moreover, since $\langle E_{\mathrm{out}}[v],U s_j\rangle\in\R$ takes unrestricted positive or negative values while $\exp(\cdot)>0$ everywhere, the head freely promotes prefix-consistent candidates in $\mathcal{S}_j$ and suppresses inconsistent ones.
Initializing $U=0$ yields $\Delta_j\equiv 0$, recovering the exact pretrained parallel drafter at the start of training.
In chain mode ($B=1$), \dspruce{} selects $\xh_j=\argmax_{v\in\mathcal{V}} q_j(v)$ sequentially.

\begin{algorithm}[t]
\caption{Draft Tree Construction in \dspruce{} (Single Round)}
\label{alg:tree}
\small
\begin{algorithmic}[1]
\REQUIRE Backbone outputs $u_{1:K},b_{1:K}$, anchor $x_a$, beam width $B$, node budget $N$
\ENSURE Token, parent, and depth arrays for $N$ draft nodes; tree mask $A_{\mathrm{anc}}\in\{0,1\}^{(N+1)\times(N+1)}$
\STATE In parallel for $j\in\{1,\dots,K\}$, compute $\mathcal{S}_j\leftarrow\topM(b_j)$, $v^{\mathrm{o}}_j$, $\ell_j$, $\tilde{\mathcal{S}}_j\leftarrow\mathcal{S}_j\cup\{v^{\mathrm{o}}_j\}$, $E_j\leftarrow(E_{\mathrm{out}}U)[\mathcal{S}_j]$, and $(G_j,I_j)$
\STATE Initialize $\mathrm{tok}\leftarrow[x_a,\dots,x_a]$, $s\leftarrow\zero_{B\times r}$, $C\leftarrow[0,-\infty,\dots,-\infty]$, $\mathrm{par\_id}\leftarrow[-1,\dots,-1]$
\FOR{$j=1$ \TO $K$}
  \STATE For each beam entry $e\in\{1,\dots,B\}$, update $s[e]$ from $\mathrm{tok}[e]$ and $(G_j,I_j)$, compute $b_j[\mathcal{S}_j]+E_j s[e]$, and evaluate $\log q_{e,j}$ on $\tilde{\mathcal{S}}_j$ via Equation~\eqref{eq:treelogq}
  \STATE Expand top-$B$ tokens of $\log q_{e,j}$ per entry $e$, append $B^2$ candidates with scores $C[e]+\log q_{e,j}$ to the pool, and keep the top-$B$ children as the next beam
\ENDFOR
\STATE Select top-$N$ nodes from the $KB^2$ pooled candidates by cumulative score (tie-breaking toward shallower depth), sort by depth, form $A_{\mathrm{anc}}$, and return
\end{algorithmic}
\end{algorithm}

\subsection{Vocabulary-Size-Independent Exact Computation}
\label{sec:fast}
Because $\Delta_j(v)=0$ outside $\mathcal{S}_j$, all $O(V)$ work can be performed once before the sequential loop over $j=1,\dots,K$ by precomputing the off-shortlist maximizer and log-sum-exp in parallel across all $K$ positions:
\begin{equation}
v^{\mathrm{o}}_j = \argmax_{v\notin\mathcal{S}_j} b_j(v), \qquad
\ell_j = \lse\bigl(\{b_j(v)\}_{v\notin\mathcal{S}_j}\bigr).
\label{eq:tail-pre}
\end{equation}

\begin{lemma}[Exact log-probabilities via off-shortlist precomputation]
\label{lem:tail}
For any $s_j\in\R^r$, the full-vocabulary log-normalizer $Z_j$ and log-probability $\log q_j(v)$ satisfy
\begin{equation}
Z_j = \lse\Bigl(\{b_j(v)+\Delta_j(v)\}_{v\in\mathcal{S}_j},\,\ell_j\Bigr), \qquad
\log q_j(v) = b_j(v)+\Delta_j(v)-Z_j,
\label{eq:treelogq}
\end{equation}
and the off-shortlist maximizer of $\log q_j(v)$ over $v\notin\mathcal{S}_j$ is always $v^{\mathrm{o}}_j$, independent of $s_j$. (Proof in Appendix~\ref{app:proofs}.)
\end{lemma}

By Lemma~\ref{lem:tail}, exact full-vocabulary selection $\argmax_{v\in\mathcal{V}} q_j(v)$ reduces to comparing at most $M+1$ candidates over $\tilde{\mathcal{S}}_j=\mathcal{S}_j\cup\{v^{\mathrm{o}}_j\}$, and all $O(V)$ work ($\topM(b_j)$, $v^{\mathrm{o}}_j$, and $\ell_j$) executes once in parallel before the sequential loop.
At inference, we combine this reduction with two precomputations:
\begin{enumerate}
\item \textbf{Precomputed low-rank correction table.} Once after training, we multiply and store $E_{\mathrm{out}}U\in\R^{V\times r}$. At step $j$, evaluating $\Delta_j(v)$ in Equation~\eqref{eq:corr} reduces to indexing the $M$ rows $(E_{\mathrm{out}}U)[\mathcal{S}_j]\in\R^{M\times r}$ and computing one matrix--vector product with $s_j\in\R^r$ in $O(Mr)$ time, eliminating both $V$ and $d$ from the loop.
\item \textbf{Gate-input decomposition and table lookup.} Partitioning $W_g=[W_g^{(c)},W_g^{(u)}]$ and $W_i=[W_i^{(c)},W_i^{(u)}]$ into $r\times r$ blocks matching the two halves of $z_j$ in Equation~\eqref{eq:z}, we compute the hidden-state terms $G_j=W_g^{(u)}(W_u u_j+\beta_u)+\beta_g$ and $I_j=W_i^{(u)}(W_u u_j+\beta_u)+\beta_i$ in parallel across all $K$ positions before the loop, and fetch $[\bar c(\xh_{j-1})W_g^{(c)\top},\bar c(\xh_{j-1})W_i^{(c)\top}]$ at step $j$ from a $V\times 2r$ table precomputed once after training.
\end{enumerate}
Consequently, each sequential step performs only $O(r)$ elementwise state updates, an $M\times r$ inner-product slice, and reduction over $M+1$ scalars, reducing per-step sequential complexity to $O(Mr)$ independent of $V$.

\subsection{Conditional Tree Construction and Verification}
\label{sec:tree}
Because $u_{1:K},b_{1:K}$ and $(\mathcal{S}_j,v^{\mathrm{o}}_j,\ell_j)$ are shared across branches and only $s_j\in\R^r$ varies per branch at $O(Mr)$ cost, \dspruce{} runs one backbone pass and expands branch states via beam search of width $B$ (Algorithm~\ref{alg:tree}).
For a node $u$ with branch prefix $\mathrm{path}(u)=(y_1,\dots,y_d)$, we score $u$ by cumulative conditional log-probability $C(u)=\sum_{k=1}^d \log q_k(y_k\mid x_{\le a},y_{<k})$ ($C=0$ at the root), approximating expected acceptance $\sum_u \exp(C(u))$ \citep{ringel2026ddtree,huang2026mfd} for branch-dependent distributions in $O(BMr)$ per depth (fused kernel in Appendix~\ref{app:code}).

\begin{lemma}[Connectivity of top-$N$ nodes]
\label{lem:treeconn}
Under shallow-first tie-breaking, the top-$N$ candidates ranked by cumulative score $C(u)$ always form a connected rooted tree containing $x_a$. (Proof in Appendix~\ref{app:proofs}.)
\end{lemma}

During verification, the target evaluates $x_a$ and the $N$ nodes in one pass under $A_{\mathrm{anc}}$ and draws $x^\star_u\sim p_T(\cdot\mid x_{\le a},\mathrm{path}(u))$ at each node $u$ (argmax at $T=0$, independent sampling at $T>0$), while the draft tree itself remains deterministic at all temperatures.
Traversal follows matching children $w$ with token $x^\star_u$ from the root and appends $x^\star_u$ at the terminal node before compacting accepted KV entries.

\begin{proposition}[Output distribution invariance]
\label{prop:treeexact}
For any temperature $T\ge 0$, \dspruce{} emits tokens distributed identically to standalone target autoregressive decoding under $p_T$, matching greedy decoding bit-for-bit up to numerical precision at $T=0$. (Proof in Appendix~\ref{app:proofs}.)
\end{proposition}

\subsection{Distillation Training}
\label{sec:train}
We train \dspruce{} by distilling from the frozen target model on target-regenerated responses.
For each sampled anchor position $a$ and masked block $z_a=(x_a,\mathrm{MASK},\dots,\mathrm{MASK})$, we feed ground-truth prefix tokens $x_{a:a+K-1}$ into the recurrent head via teacher forcing and minimize the position-decayed KL divergence of DFlash \citep{chen2026dflash} against the stop-gradient teacher distribution $\pi_{a,j}=\mathrm{sg}\bigl[p(\cdot\mid x_{\le a+j-1})\bigr]$:
\begin{equation}
\mathcal{L} = \sum_{a}\sum_{j=1}^{K} w_j\,\KL\bigl(\pi_{a,j}\,\|\,q_{a,j}\bigr), \qquad w_j = e^{-(j-1)/\gamma}.
\label{eq:loss}
\end{equation}
For memory efficiency, we evaluate Equation~\eqref{eq:loss} as a 513-bin KL over the teacher's top-512 tokens $\mathcal{T}_{a,j}$ plus one aggregated tail bin $\pi^{\mathrm{tail}}_{a,j}=\sum_{v\notin\mathcal{T}_{a,j}}\pi_{a,j}(v)$ against $q^{\mathrm{tail}}_{a,j}=1-\sum_{v\in\mathcal{T}_{a,j}}q_{a,j}(v)$; because \dspruce{} preserves full-vocabulary support ($q_{a,j}(v)>0$ across $\mathcal{V}$), $q^{\mathrm{tail}}_{a,j}>0$ holds strictly and the loss remains finite even when target tokens fall outside $\mathcal{S}_j$.
We initialize the backbone from pretrained DFlash weights and jointly update both the backbone and recurrent head, supervising only the corrected output $q_{a,j}$ ($\gamma=14$ for $K=31$).

\section{Experiments}
\label{sec:frozen}

\subsection{Experimental Setup}
\label{sec:fsetup}
\paragraph{Models, benchmarks, and metrics.}
We evaluate three target models on a single NVIDIA H100 96GB GPU: \textbf{Qwen3-4B} and \textbf{Qwen3-8B} \citep{yang2025qwen3} in non-thinking mode (max 2048 new tokens), and hybrid Gated-DeltaNet \textbf{Qwen3.5-4B} in thinking mode (max 4096 new tokens).
Following the unified eight-benchmark suite of DFlash, Domino, and DARTree, we evaluate mathematical reasoning on GSM8K \citep{cobbe2021gsm8k}, MATH-500 \citep{lightman2023verify}, and AIME~2025 (30 problems), code generation on HumanEval \citep{chen2021codex} (164 problems), MBPP \citep{austin2021mbpp}, and LiveCodeBench \citep{jain2025livecodebench}, and dialogue/instruction following on MT-Bench \citep{zheng2023judging} (80 two-turn dialogues) and Alpaca \citep{taori2023alpaca} (128 prompts with seed 0 unless noted), at temperatures $T\in\{0,1\}$.
To eliminate hardware and measurement confounders, all baselines are re-evaluated on the same H100 hardware: HuggingFace Transformers (HF) runs use MFD's official host harness measuring decode wall-clock speedup (excluding prefill) against per-prompt in-process AR; vLLM runs follow DFlash's official end-to-end throughput protocol; and SGLang runs follow MFD's decode protocol at batch 1 and closed-loop throughput across concurrency $c\in\{1,2,4,8,16,32\}$ over 320 mixed prompts.

\paragraph{Baselines and training.}
We compare against official checkpoints and implementations of \textbf{DFlash} \citep{chen2026dflash}, \textbf{Domino} \citep{huang2026domino}, \textbf{DDTree} \citep{ringel2026ddtree}, \textbf{DARTree} \citep{li2026dartree} (official 64-node setting), \textbf{MFD} and distilled \textbf{MFD-D} \citep{huang2026mfd}, \textbf{DForkTree} \citep{zheng2026dforktree}, \textbf{DSpark} \citep{cheng2026dspark}, and \textbf{EAGLE-3} \citep{li2025eagle3}.
For HF tree methods, we sweep budgets $N\in\{16,64,128,256\}$ and report each method's best budget in Table~\ref{tab:hfmain} (full sweep and MFD-100K in Appendix~\ref{app:fulltables}).
\dspruce{} ($K=31, r=256, M=128, \gamma=14$) is jointly trained for 2 epochs on 1.42M target-regenerated Open-PerfectBlend dialogues (backbone LR $10^{-4}$, head LR $6\times 10^{-4}$), and both chain ($B=1$) and tree ($B=8$) modes evaluate the exact same checkpoint (Appendix~\ref{app:repro}).

\begin{table}[t]
\centering
\caption{Main HuggingFace evaluation on Qwen3-4B and Qwen3-8B at batch size 1 on H100. Each benchmark cell reports decode speedup over AR ($\times$) with mean acceptance length ($\tau$) in parentheses; \textbf{Avg.} gives the 8-benchmark mean speedup ($\times$) and mean $\tau$. Tree methods show their best budget $N\in\{16,64,128,256\}$ (full sweep in Appendix~\ref{app:fulltables}).}
\label{tab:hfmain}
\scriptsize
\setlength{\tabcolsep}{2.6pt}
\resizebox{\textwidth}{!}{%
\begin{tabular}{cclccccccccc|c}
\toprule
Model & $T$ & Method & $N$ & GSM8K & MATH & AIME25 & HEval & MBPP & LCB & MT-B & Alpaca & \textbf{Avg.\ ($\tau$)} \\
\midrule
\multirow{14}{*}{\rotatebox[origin=c]{90}{Qwen3-4B}}
 & \multirow{7}{*}{0}
   & DFlash & lin & 4.79 (6.4) & 5.64 (7.5) & 5.32 (7.1) & 4.80 (6.4) & 4.32 (5.8) & 5.64 (7.5) & 2.55 (3.4) & 2.08 (2.8) & 4.39$\times$ (5.88) \\
 & & Domino & lin & 6.96 (9.7) & 5.93 (8.2) & 5.24 (7.3) & 4.92 (6.8) & 4.72 (6.6) & 5.48 (7.6) & 2.89 (4.0) & 2.52 (3.5) & 4.83$\times$ (6.70) \\
 & & DDTree & 256 & 6.56 (8.9) & 7.52 (10.3) & 7.03 (9.7) & 6.85 (9.3) & 6.39 (8.7) & 7.26 (10.0) & 4.01 (5.5) & 3.38 (4.6) & 6.13$\times$ (8.37) \\
 & & DARTree & 64 & 8.31 (12.6) & 7.52 (11.4) & 6.68 (10.1) & 6.54 (9.9) & 6.35 (9.6) & 6.52 (9.8) & 4.06 (6.1) & 3.68 (\textbf{5.5}) & 6.21$\times$ (9.37) \\
 & & MFD & 256 & 9.16 (12.8) & 8.67 (12.2) & 8.05 (11.4) & 7.58 (10.6) & 7.28 (10.2) & 7.93 (11.2) & 4.53 (6.4) & 3.85 (5.4) & 7.13$\times$ (10.01) \\
 & & \dspruce{} (chain) & lin & 9.23 (9.7) & 9.61 (9.9) & 8.16 (8.4) & 7.42 (7.7) & 6.74 (7.0) & 8.78 (9.3) & 3.74 (3.9) & 3.12 (3.2) & 7.10$\times$ (7.38) \\
 & & \textbf{\dspruce{}} & 256 & \textbf{14.66} (\textbf{15.8}) & \textbf{15.13} (\textbf{15.8}) & \textbf{13.25} (\textbf{13.7}) & \textbf{12.21} (\textbf{12.9}) & \textbf{11.03} (\textbf{11.7}) & \textbf{13.48} (\textbf{14.5}) & \textbf{6.23} (\textbf{6.5}) & \textbf{5.25} (5.4) & \textbf{11.41$\times$} (\textbf{12.03}) \\
\cmidrule(l){2-13}
 & \multirow{7}{*}{1}
   & DFlash & lin & 4.28 (5.7) & 4.37 (5.8) & 3.36 (4.5) & 4.22 (5.6) & 3.81 (5.1) & 4.18 (5.6) & 2.26 (3.0) & 2.01 (2.7) & 3.56$\times$ (4.75) \\
 & & Domino & lin & 5.73 (8.0) & 4.24 (5.9) & 3.10 (4.3) & 4.27 (5.9) & 3.88 (5.4) & 3.81 (5.3) & 2.34 (3.2) & 2.20 (3.1) & 3.70$\times$ (5.12) \\
 & & DDTree & 256 & 5.84 (8.0) & 6.24 (8.6) & 5.16 (7.1) & 6.30 (8.6) & 5.86 (8.0) & 5.68 (7.9) & 3.65 (5.0) & 3.22 (4.4) & 5.24$\times$ (7.21) \\
 & & DARTree & 64 & 7.19 (10.8) & 5.86 (8.8) & 4.59 (6.8) & 5.86 (8.7) & 5.68 (8.5) & 5.15 (7.7) & 3.56 (5.3) & 3.39 (5.08) & 5.16$\times$ (7.72) \\
 & & MFD & 256 & 7.88 (11.1) & 6.86 (9.7) & 5.20 (7.4) & 6.91 (9.7) & 6.55 (9.2) & 6.25 (8.9) & 4.02 (5.69) & 3.60 (5.08) & 5.91$\times$ (8.34) \\
 & & \dspruce{} (chain) & lin & 7.21 (7.5) & 6.74 (6.9) & 4.97 (5.1) & 6.41 (6.6) & 5.79 (6.0) & 5.51 (5.8) & 3.30 (3.4) & 2.90 (3.0) & 5.35$\times$ (5.53) \\
 & & \textbf{\dspruce{}} & 256 & \textbf{12.54} (\textbf{13.4}) & \textbf{11.27} (\textbf{11.7}) & \textbf{8.48} (\textbf{8.8}) & \textbf{10.82} (\textbf{11.4}) & \textbf{9.89} (\textbf{10.4}) & \textbf{9.19} (\textbf{9.9}) & \textbf{5.53} (\textbf{5.71}) & \textbf{4.95} (\textbf{5.12}) & \textbf{9.08$\times$} (\textbf{9.54}) \\
\midrule
\multirow{14}{*}{\rotatebox[origin=c]{90}{Qwen3-8B}}
 & \multirow{7}{*}{0}
   & DFlash & lin & 4.73 (6.4) & 5.75 (7.7) & 5.16 (6.9) & 4.74 (6.4) & 4.28 (5.8) & 5.43 (7.3) & 2.52 (3.4) & 2.09 (2.8) & 4.34$\times$ (5.83) \\
 & & Domino & lin & 6.91 (9.6) & 6.14 (8.5) & 5.25 (7.3) & 5.09 (7.1) & 4.78 (6.7) & 5.36 (7.5) & 2.93 (4.1) & 2.58 (3.6) & 4.88$\times$ (6.78) \\
 & & DDTree & 256 & 6.67 (9.0) & 7.59 (10.4) & 6.97 (9.6) & 6.84 (9.3) & 6.38 (8.6) & 6.84 (9.5) & 3.92 (5.4) & 3.44 (4.7) & 6.08$\times$ (8.31) \\
 & & DARTree & 64 & 8.39 (12.6) & 7.70 (11.6) & 7.08 (10.7) & 6.79 (10.2) & 6.44 (9.7) & 6.64 (10.1) & 4.04 (6.1) & 3.73 (\textbf{5.6}) & 6.35$\times$ (9.56) \\
 & & MFD & 256 & 9.29 (12.8) & 8.85 (12.4) & 7.99 (11.3) & 7.79 (10.9) & 7.32 (10.1) & 7.95 (11.4) & 4.52 (6.3) & 3.91 (5.4) & 7.20$\times$ (10.07) \\
 & & \dspruce{} (chain) & lin & 9.87 (10.3) & 10.05 (10.3) & 8.67 (8.9) & 7.74 (8.0) & 6.67 (6.9) & 8.20 (8.7) & 3.76 (3.9) & 3.21 (3.3) & 7.27$\times$ (7.52) \\
 & & \textbf{\dspruce{}} & 128 & \textbf{14.82} (\textbf{15.5}) & \textbf{15.29} (\textbf{15.6}) & \textbf{13.71} (\textbf{13.8}) & \textbf{12.29} (\textbf{12.6}) & \textbf{10.73} (\textbf{11.0}) & \textbf{12.81} (\textbf{13.7}) & \textbf{6.25} (\textbf{6.4}) & \textbf{5.35} (5.4) & \textbf{11.41$\times$} (\textbf{11.74}) \\
\cmidrule(l){2-13}
 & \multirow{7}{*}{1}
   & DFlash & lin & 4.23 (5.7) & 4.38 (5.9) & 3.33 (4.4) & 3.94 (5.3) & 3.68 (5.0) & 3.90 (5.2) & 2.18 (2.9) & 1.92 (2.6) & 3.44$\times$ (4.61) \\
 & & Domino & lin & 5.20 (7.2) & 4.20 (5.8) & 3.22 (4.5) & 3.97 (5.5) & 3.76 (5.3) & 3.91 (5.4) & 2.26 (3.1) & 2.10 (2.9) & 3.58$\times$ (4.98) \\
 & & DDTree & 256 & 6.22 (8.5) & 6.02 (8.4) & 4.96 (7.0) & 5.89 (8.1) & 5.68 (7.8) & 5.74 (8.0) & 3.46 (4.8) & 3.18 (4.4) & 5.14$\times$ (7.10) \\
 & & DARTree & 64 & 6.70 (10.0) & 5.54 (8.3) & 4.47 (6.7) & 5.40 (8.1) & 5.38 (8.1) & 5.05 (7.6) & 3.37 (5.1) & 3.26 (4.87) & 4.90$\times$ (7.32) \\
 & & MFD & 256 & 8.13 (11.2) & 6.86 (9.8) & 5.45 (7.9) & 6.48 (9.1) & 6.32 (8.8) & 6.35 (9.0) & 3.84 (\textbf{5.5}) & 3.53 (\textbf{4.94}) & 5.87$\times$ (8.27) \\
 & & \dspruce{} (chain) & lin & 7.69 (8.0) & 6.68 (6.8) & 4.97 (5.0) & 6.00 (6.1) & 5.37 (5.5) & 5.95 (6.3) & 3.20 (3.3) & 2.88 (2.9) & 5.34$\times$ (5.50) \\
 & & \textbf{\dspruce{}} & 128 & \textbf{12.10} (\textbf{12.5}) & \textbf{11.10} (\textbf{11.3}) & \textbf{8.22} (\textbf{8.3}) & \textbf{9.66} (\textbf{9.8}) & \textbf{9.14} (\textbf{9.3}) & \textbf{9.20} (\textbf{9.8}) & \textbf{5.29} (5.3) & \textbf{4.85} (4.88) & \textbf{8.70$\times$} (\textbf{8.91}) \\
\bottomrule
\end{tabular}%
}
\end{table}

\begin{table}[t]
\centering
\caption{HuggingFace evaluation on hybrid linear-attention \textbf{Qwen3.5-4B} with thinking mode enabled (max 4096 tokens, H100, batch size 1; standalone AR is 31.0--31.1~tok/s; decode speedup ($\tau$), best budget $N{=}256$, full sweep in Appendix~\ref{app:fulltables}).}
\label{tab:hfq35}
\scriptsize
\setlength{\tabcolsep}{2.8pt}
\resizebox{\textwidth}{!}{%
\begin{tabular}{clccccccccc|c}
\toprule
$T$ & Method & $N$ & GSM8K & MATH & AIME25 & HEval & MBPP & LCB & MT-B & Alpaca & \textbf{Avg.\ ($\tau$)} \\
\midrule
\multirow{5}{*}{0}
 & DFlash & lin & 4.74 (6.0) & 5.66 (7.1) & 5.60 (7.0) & 5.63 (7.1) & 5.33 (6.7) & 4.40 (5.5) & 3.98 (5.0) & 3.95 (5.0) & 4.91$\times$ (6.17) \\
 & DDTree & 256 & 6.28 (8.2) & 7.16 (9.4) & 7.30 (9.6) & 7.40 (9.7) & 6.78 (8.9) & 5.91 (7.8) & 5.58 (7.4) & 5.56 (7.3) & 6.50$\times$ (8.53) \\
 & MFD & 256 & 8.09 (10.9) & 8.51 (11.5) & 8.30 (11.2) & 8.58 (11.6) & 7.98 (10.7) & 6.84 (9.2) & 6.47 (8.8) & 6.43 (8.7) & 7.65$\times$ (10.32) \\
 & \dspruce{} (chain) & lin & 7.75 (8.1) & 8.57 (9.0) & 8.11 (8.5) & 8.73 (9.2) & 7.42 (7.8) & 6.11 (6.4) & 5.57 (5.9) & 5.74 (6.0) & 7.25$\times$ (7.62) \\
 & \textbf{\dspruce{}} & 256 & \textbf{12.21} (\textbf{13.3}) & \textbf{13.29} (\textbf{14.5}) & \textbf{12.03} (\textbf{13.1}) & \textbf{13.35} (\textbf{14.6}) & \textbf{11.75} (\textbf{12.9}) & \textbf{9.67} (\textbf{10.5}) & \textbf{8.64} (\textbf{9.4}) & \textbf{8.97} (\textbf{9.8}) & \textbf{11.24$\times$} (\textbf{12.26}) \\
\midrule
\multirow{5}{*}{1}
 & DFlash & lin & 3.17 (4.0) & 3.93 (4.9) & 3.69 (4.6) & 3.94 (4.9) & 3.41 (4.3) & 2.91 (3.7) & 2.43 (3.1) & 2.31 (2.9) & 3.23$\times$ (4.04) \\
 & DDTree & 256 & 4.65 (6.2) & 5.51 (7.3) & 5.32 (7.1) & 5.65 (7.5) & 4.90 (6.5) & 4.35 (5.8) & 3.66 (4.9) & 3.52 (4.7) & 4.70$\times$ (6.25) \\
 & MFD & 256 & 5.25 (7.2) & 5.99 (8.2) & 5.70 (7.8) & 6.00 (8.2) & 5.35 (7.3) & 4.70 (6.4) & 3.89 (5.3) & 3.71 (5.1) & 5.07$\times$ (6.93) \\
 & \dspruce{} (chain) & lin & 4.28 (4.5) & 5.25 (5.5) & 4.93 (5.2) & 5.23 (5.5) & 4.38 (4.6) & 3.74 (3.9) & 3.13 (3.3) & 3.00 (3.1) & 4.24$\times$ (4.44) \\
 & \textbf{\dspruce{}} & 256 & \textbf{7.40} (\textbf{8.1}) & \textbf{8.89} (\textbf{9.7}) & \textbf{7.89} (\textbf{8.6}) & \textbf{8.81} (\textbf{9.6}) & \textbf{7.35} (\textbf{8.0}) & \textbf{6.39} (\textbf{6.9}) & \textbf{5.09} (\textbf{5.5}) & \textbf{4.79} (\textbf{5.2}) & \textbf{7.08$\times$} (\textbf{7.70}) \\
\bottomrule
\end{tabular}%
}
\end{table}

\begin{table}[!t]
\centering
\caption{vLLM evaluation with CUDA graphs at batch size 1 on H100 (end-to-end speedup over AR ($\times$); standalone AR is 195 tok/s on 4B and 120 tok/s on 8B; \dspruce{} uses $K{=}31$). \textbf{Avg.\ ($\tau$)} reports 8-benchmark mean speedup and mean acceptance length.}
\label{tab:vllm}
\scriptsize
\setlength{\tabcolsep}{2.9pt}
\resizebox{\textwidth}{!}{%
\begin{tabular}{cclcccccccc|c}
\toprule
Model & $T$ & Method & GSM8K & MATH & AIME25 & HEval & MBPP & LCB & MT-B & Alpaca & \textbf{Avg.\ ($\tau$)} \\
\midrule
\multirow{10}{*}{\rotatebox[origin=c]{90}{Qwen3-4B}}
 & \multirow{5}{*}{0}
   & EAGLE-3 & 3.07 & 2.88 & 2.70 & 2.54 & 2.30 & 2.70 & 1.53 & 1.37 & 2.39$\times$ (4.30) \\
 & & DSpark ($K{=}7$) & 4.68 & 4.68 & 4.37 & 4.21 & 4.04 & 4.30 & 2.88 & 2.74 & 3.99$\times$ (5.38) \\
 & & DFlash ($K{=}15$) & 4.73 & 5.87 & 5.53 & 4.90 & 4.29 & 5.30 & 2.58 & 2.19 & 4.42$\times$ (5.83) \\
 & & \dspruce{} (chain) & 6.65 & 6.97 & 6.17 & 5.35 & 4.92 & 6.05 & 2.71 & 2.32 & 5.14$\times$ (7.37) \\
 & & \textbf{\dspruce{} ($N{=}64$)} & \textbf{8.33} & \textbf{8.73} & \textbf{7.71} & \textbf{6.97} & \textbf{6.47} & \textbf{7.46} & \textbf{3.58} & \textbf{3.21} & \textbf{6.56$\times$ (10.53)} \\
\cmidrule(l){2-12}
 & \multirow{5}{*}{1}
   & EAGLE-3 & 2.78 & 2.39 & 1.97 & 2.37 & 2.11 & 2.07 & 1.41 & 1.27 & 2.05$\times$ (3.69) \\
 & & DSpark ($K{=}7$) & 4.14 & 3.75 & 3.14 & 3.69 & 3.58 & 3.47 & 2.57 & 2.42 & 3.35$\times$ (4.53) \\
 & & DFlash ($K{=}15$) & 4.24 & 4.55 & 3.46 & 4.33 & 3.92 & 4.00 & 2.32 & 2.05 & 3.61$\times$ (4.73) \\
 & & \dspruce{} (chain) & 5.07 & 4.79 & 3.75 & 4.73 & 4.14 & 3.86 & 2.35 & 2.11 & 3.85$\times$ (5.48) \\
 & & \textbf{\dspruce{} ($N{=}64$)} & \textbf{6.62} & \textbf{6.51} & \textbf{4.81} & \textbf{6.15} & \textbf{5.44} & \textbf{5.18} & \textbf{3.21} & \textbf{2.92} & \textbf{5.10$\times$ (8.42)} \\
\midrule
\multirow{10}{*}{\rotatebox[origin=c]{90}{Qwen3-8B}}
 & \multirow{5}{*}{0}
   & EAGLE-3 & 3.17 & 3.05 & 2.79 & 2.69 & 2.43 & 2.83 & 1.66 & 1.53 & 2.52$\times$ (4.47) \\
 & & DSpark ($K{=}7$) & 4.96 & 4.90 & 4.54 & 4.45 & 4.19 & 4.32 & 2.95 & 2.83 & 4.14$\times$ (5.46) \\
 & & DFlash ($K{=}15$) & 4.94 & 6.00 & 5.64 & 4.89 & 4.39 & 5.10 & 2.53 & 2.19 & 4.46$\times$ (5.81) \\
 & & \dspruce{} (chain) & 7.38 & 7.72 & 6.82 & 5.88 & 5.08 & 6.05 & 2.77 & 2.51 & 5.53$\times$ (7.60) \\
 & & \textbf{\dspruce{} ($N{=}64$)} & \textbf{9.15} & \textbf{9.64} & \textbf{8.60} & \textbf{7.55} & \textbf{6.74} & \textbf{8.15} & \textbf{3.87} & \textbf{3.47} & \textbf{7.15$\times$ (10.78)} \\
\cmidrule(l){2-12}
 & \multirow{5}{*}{1}
   & EAGLE-3 & 2.72 & 2.51 & 2.06 & 2.33 & 2.12 & 2.31 & 1.46 & 1.39 & 2.11$\times$ (3.74) \\
 & & DSpark ($K{=}7$) & 4.21 & 3.83 & 3.13 & 3.79 & 3.49 & 3.49 & 2.52 & 2.46 & 3.36$\times$ (4.41) \\
 & & DFlash ($K{=}15$) & 4.20 & 4.33 & 3.64 & 4.03 & 3.71 & 4.15 & 2.26 & 1.98 & 3.54$\times$ (4.58) \\
 & & \dspruce{} (chain) & 5.36 & 5.05 & 3.74 & 4.54 & 4.16 & 4.39 & 2.36 & 2.17 & 3.97$\times$ (5.41) \\
 & & \textbf{\dspruce{} ($N{=}64$)} & \textbf{7.46} & \textbf{6.89} & \textbf{5.24} & \textbf{6.22} & \textbf{5.68} & \textbf{5.79} & \textbf{3.35} & \textbf{3.07} & \textbf{5.46$\times$ (8.35)} \\
\bottomrule
\end{tabular}%
}
\end{table}

\begin{table}[!t]
\centering
\caption{SGLang evaluation on Qwen3-4B and Qwen3-8B on H100. Left: 8-benchmark batch-1 decode speedup ($\tau$) in bf16 at $T\in\{0,1\}$ (best budget $N\in\{31,63\}$). Right: closed-loop serving speedup over same-session AR across concurrency $c\in\{1,\dots,32\}$ over 320 mixed prompts at $T=0$ (best configuration over bf16/FP8 draft, tree budgets $N\in\{7,15,31,63\}$, or chain widths $L\in\{8,16,32\}$; baseline session AR tok/s shown, remeasured \dspruce{} session AR in Appendix~\ref{app:fulltables}). Full per-benchmark and $T=1$ concurrency tables appear in Appendix~\ref{app:fulltables}.}
\label{tab:sglang}
\scriptsize
\setlength{\tabcolsep}{3.4pt}
\resizebox{\textwidth}{!}{%
\begin{tabular}{llcc|cccccc}
\toprule
 & & \multicolumn{2}{c|}{Batch-1 8-Bench Avg.\ ($\tau$)} & \multicolumn{6}{c}{Closed-Loop Concurrency Speedup ($T=0$)} \\
Model & Method & $T=0$ & $T=1$ & $c=1$ & $c=2$ & $c=4$ & $c=8$ & $c=16$ & $c=32$ \\
\midrule
\multirow{7}{*}{Qwen3-4B}
 & AR (tok/s) & 205 tok/s & 205 tok/s & 201 & 381 & 735 & 1,366 & 2,318 & 3,567 \\
 & DFlash & 3.78$\times$ (5.81) & 3.10$\times$ (4.79) & 3.77$\times$ & 3.65$\times$ & 3.57$\times$ & 3.22$\times$ & 2.96$\times$ & 2.70$\times$ \\
 & DDTree & 4.21$\times$ (7.63) & 3.58$\times$ (6.56) & 4.10$\times$ & 4.04$\times$ & 3.69$\times$ & 3.36$\times$ & 2.89$\times$ & 2.24$\times$ \\
 & MFD & 5.08$\times$ (9.24) & 4.16$\times$ (7.66) & 4.84$\times$ & 4.58$\times$ & 4.10$\times$ & 3.27$\times$ & 2.68$\times$ & 2.01$\times$ \\
 & MFD-D & 5.03$\times$ (9.25) & 4.09$\times$ (7.58) & 4.80$\times$ & 4.49$\times$ & 3.94$\times$ & 3.67$\times$ & 3.22$\times$ & 2.22$\times$ \\
 & \dspruce{} (chain) & 4.45$\times$ (7.41) & 3.38$\times$ (5.63) & 4.18$\times$ & 4.13$\times$ & 3.86$\times$ & 3.55$\times$ & 3.20$\times$ & \textbf{2.92$\times$} \\
 & \textbf{\dspruce{}} & \textbf{5.71$\times$} (\textbf{10.54}) & \textbf{4.49$\times$} (\textbf{8.37}) & \textbf{5.45$\times$} & \textbf{5.19$\times$} & \textbf{4.61$\times$} & \textbf{3.87$\times$} & \textbf{3.23$\times$} & 2.57$\times$ \\
\midrule
\multirow{7}{*}{Qwen3-8B}
 & AR (tok/s) & 123 tok/s & 123 tok/s & 122 & 234 & 457 & 879 & 1,439 & 2,375 \\
 & DFlash & 4.10$\times$ (5.75) & 3.29$\times$ (4.62) & 4.05$\times$ & 4.03$\times$ & 3.88$\times$ & 3.59$\times$ & 3.50$\times$ & 3.00$\times$ \\
 & DDTree & 4.80$\times$ (7.59) & 4.04$\times$ (6.43) & 4.79$\times$ & 4.52$\times$ & 4.29$\times$ & 3.74$\times$ & 3.50$\times$ & 2.73$\times$ \\
 & MFD & 5.91$\times$ (9.23) & 4.68$\times$ (7.38) & 5.74$\times$ & 5.42$\times$ & 4.79$\times$ & 3.88$\times$ & 3.29$\times$ & 2.23$\times$ \\
 & MFD-D & 5.86$\times$ (9.17) & 4.72$\times$ (7.45) & 5.77$\times$ & 5.39$\times$ & 4.74$\times$ & 4.28$\times$ & \textbf{4.02$\times$} & 2.44$\times$ \\
 & \dspruce{} (chain) & 5.07$\times$ (7.49) & 3.72$\times$ (5.51) & 4.86$\times$ & 4.67$\times$ & 4.38$\times$ & 4.00$\times$ & 3.80$\times$ & \textbf{3.06$\times$} \\
 & \textbf{\dspruce{}} & \textbf{6.53$\times$} (\textbf{10.53}) & \textbf{5.13$\times$} (\textbf{8.36}) & \textbf{6.36$\times$} & \textbf{6.05$\times$} & \textbf{5.27$\times$} & \textbf{4.70$\times$} & 3.89$\times$ & 2.77$\times$ \\
\bottomrule
\end{tabular}%
}
\end{table}

\subsection{Evaluation on HuggingFace Transformers}
\label{sec:main}
\paragraph{Qwen3-4B and Qwen3-8B.}
Table~\ref{tab:hfmain} shows that \dspruce{} achieves the highest speedup across all 32 benchmark--temperature--model combinations and the largest mean acceptance length $\tau$ in 28 of 32 settings (and highest 8-benchmark mean $\tau$ in all four blocks).
At $T=0$, \dspruce{} (chain) alone accelerates decoding by $7.10\times$ on Qwen3-4B and $7.27\times$ on Qwen3-8B, outperforming chain DFlash ($4.39\times$ and $4.34\times$) and Domino ($4.83\times$ and $4.88\times$) by $+47\%$ to $+68\%$ and matching or exceeding 256-node MFD ($7.13\times$ and $7.20\times$) without branching.
Expanding conditional trees with \dspruce{} from the same checkpoint raises mean speedup to $11.41\times$ on both 4B ($\tau=12.03$ at $N{=}256$) and 8B ($\tau=11.74$ at $N{=}128$; $\tau=12.19$ at $N{=}256$), surpassing the strongest prior tree baseline MFD by $+60\%$ on 4B and $+58\%$ on 8B, and outperforming DARTree ($6.21\times$ and $6.35\times$) by $+84\%$ and $+80\%$.
Peak speedups exceed $14.6\times$--$15.3\times$ on GSM8K and MATH-500, while open-ended MT-Bench and Alpaca improve by $+66\%$ to $+68\%$ over chain mode ($+36\%$ to $+38\%$ over MFD).
At $T=1$, where all methods follow matched sample-and-match verification, \dspruce{} reaches $9.08\times$ on 4B and $8.70\times$ on 8B, outperforming MFD ($5.91\times$ and $5.87\times$) by $+54\%$ and $+48\%$.

\paragraph{Reasoning mode on hybrid Qwen3.5-4B.}
Table~\ref{tab:hfq35} evaluates long chain-of-thought reasoning on Qwen3.5-4B, whose Gated-DeltaNet linear-attention layers are verified via exact tree state updates.
Despite high branching uncertainty inside thinking traces, \dspruce{} achieves the highest speedup and $\tau$ on all 16 benchmark--temperature settings, reaching an 8-benchmark mean speedup of $11.24\times$ ($\tau=12.26$) at $T=0$ ($+47\%$ over 256-node MFD at $7.65\times$ and $2.29\times$ DFlash at $4.91\times$) and $7.08\times$ ($\tau=7.70$) at $T=1$ ($+40\%$ over MFD at $5.07\times$).

\begin{table}[!t]
\centering
\caption{SGLang batch-1 evaluation on hybrid \textbf{Qwen3.5-4B} in thinking mode (max 4096 tokens, bf16, $T=0$, H100; standalone AR is 204~tok/s; decode speedup ($\tau$), block length or tree budget in parentheses). Evaluation under DForkTree's non-thinking protocol appears in Appendix~\ref{app:fulltables}.}
\label{tab:sglang-q35}
\scriptsize
\setlength{\tabcolsep}{2.9pt}
\resizebox{\textwidth}{!}{%
\begin{tabular}{lcccccccc|c}
\toprule
Method & GSM8K & MATH & AIME25 & HEval & MBPP & LCB & MT-B & Alpaca & \textbf{Avg.\ ($\tau$)} \\
\midrule
DFlash (16) & 3.20 (6.0) & 3.80 (7.2) & 3.79 (7.1) & 3.98 (7.5) & 3.57 (6.7) & 3.00 (5.7) & 2.81 (5.3) & 2.72 (5.1) & 3.36$\times$ (6.32) \\
DFlash (24) & 3.17 (6.3) & 3.88 (7.7) & 3.76 (7.5) & 4.04 (8.0) & 3.59 (7.2) & 2.91 (5.8) & 2.73 (5.4) & 2.65 (5.3) & 3.34$\times$ (6.64) \\
DForkTree (31) & 3.30 (8.2) & 3.95 (9.8) & 3.91 (9.6) & 4.11 (10.2) & 3.82 (9.5) & 3.18 (7.9) & 2.88 (7.1) & 2.88 (7.1) & 3.50$\times$ (8.65) \\
\dspruce{} (chain, 16) & 3.83 (7.3) & 4.21 (8.1) & 4.00 (7.7) & 4.14 (7.9) & 3.69 (7.1) & 3.12 (6.0) & 3.10 (5.9) & 2.95 (5.6) & 3.63$\times$ (6.94) \\
\dspruce{} (chain, 32) & 3.73 (8.1) & 4.14 (9.0) & 3.83 (8.3) & 4.16 (9.0) & 3.53 (7.7) & 2.89 (6.3) & 2.89 (6.3) & 2.77 (6.0) & 3.49$\times$ (7.56) \\
\dspruce{} (31) & 4.72 (10.0) & 5.20 (11.0) & 4.86 (10.3) & 5.33 (11.3) & 4.72 (10.0) & \textbf{3.90} (8.3) & \textbf{3.79} (8.0) & \textbf{3.71} (7.9) & 4.53$\times$ (9.60) \\
\textbf{\dspruce{} (63)} & \textbf{4.80} (\textbf{11.3}) & \textbf{5.37} (\textbf{12.6}) & \textbf{4.94} (\textbf{11.6}) & \textbf{5.34} (\textbf{12.5}) & \textbf{4.83} (\textbf{11.3}) & 3.89 (\textbf{9.1}) & 3.77 (\textbf{8.8}) & 3.70 (\textbf{8.7}) & \textbf{4.58$\times$} (\textbf{10.73}) \\
\bottomrule
\end{tabular}%
}
\end{table}

\begin{table}[!t]
\centering
\caption{Ablation studies on Qwen3-4B in HF. \textbf{(a)}~Component, branch-conditioning, and draft-horizon ($K$) ablations across all full-benchmark prompts (speedup ($\tau$)). \textbf{(b)}~Weighted-average per-round stage latency (ms, $T=0$) recorded by the MFD host across 8 benchmarks, plus \dspruce{} fused build latency.}
\label{tab:ablation}
\scriptsize
\begin{minipage}[t]{0.55\textwidth}
\centering
\textbf{(a) Component \& Branch-Conditioning Ablations}\\[2pt]
\setlength{\tabcolsep}{3.0pt}
\resizebox{\textwidth}{!}{%
\begin{tabular}{llcc}
\toprule
Configuration & Form & $T=0$ Avg.\ ($\tau$) & $T=1$ Avg.\ ($\tau$) \\
\midrule
DFlash baseline ($K{=}15$) & Chain & 4.39$\times$ (5.88) & 3.56$\times$ (4.75) \\
Backbone only (after joint, $K{=}31$) & Chain & 4.40$\times$ (4.53) & 3.72$\times$ (3.83) \\
Marginal tree (DDTree code, $K{=}31$) & Tree (128) & 5.03$\times$ (6.86) & 4.41$\times$ (5.99) \\
Marginal tree (beam, head off, $K{=}31$) & Tree (128) & 6.61$\times$ (6.85) & 5.81$\times$ (6.01) \\
\dspruce{} (chain, $K{=}15$, $\gamma{=}7$) & Chain & 6.50$\times$ (6.75) & 5.17$\times$ (5.35) \\
\dspruce{} (chain, $K{=}31$, $\gamma{=}14$) & Chain & 7.10$\times$ (7.38) & 5.35$\times$ (5.53) \\
\dspruce{} ($K{=}15$, $\gamma{=}7$) & Tree (128) & 9.52$\times$ (9.95) & 8.07$\times$ (8.42) \\
\dspruce{} ($K{=}31$, $\gamma{=}14$, $N{=}128$) & Tree (128) & 10.82$\times$ (11.36) & 8.81$\times$ (9.23) \\
\textbf{\dspruce{} ($K{=}31$, $\gamma{=}14$, $N{=}256$)} & \textbf{Tree (256)} & \textbf{11.41$\times$ (12.03)} & \textbf{9.08$\times$ (9.54)} \\
\bottomrule
\end{tabular}%
}
\end{minipage}\hfill
\begin{minipage}[t]{0.43\textwidth}
\centering
\textbf{(b) Per-Round Stage Breakdown (ms, $T{=}0$)}\\[2pt]
\setlength{\tabcolsep}{3.0pt}
\resizebox{\textwidth}{!}{%
\begin{tabular}{lcccc}
\toprule
Method ($N$) & Draft & Build & Verify & Commit \\
\midrule
DFlash (lin) & 4.52 & 0.00 & 26.35 & 0.36 \\
Domino (lin) & 5.41 & 0.00 & 26.43 & 0.38 \\
DDTree (256) & 4.43 & 0.47 & 25.24 & 1.46 \\
MFD (256) & 5.16 & 0.62 & 25.28 & 1.46 \\
DARTree (64) & 4.63 & 3.18 & 25.46 & 1.67 \\
\midrule
\multicolumn{5}{l}{\textbf{Sequential / Build Kernel Latency ($V{=}152\text{K}$)}} \\
Full-vocab head & \multicolumn{4}{l}{2.20 ms (scales $3.23\times$ from 32K to 256K)} \\
\dspruce{} (ours) & \multicolumn{4}{l}{\textbf{0.18 ms} (chain) / \textbf{1.33 ms} (tree, $1.18\times$)} \\
\bottomrule
\end{tabular}%
}
\end{minipage}
\end{table}

\subsection{Evaluation on Production Serving Engines (vLLM and SGLang)}
\label{sec:vllm}
\paragraph{vLLM batch-1 throughput.}
In vLLM~0.34 with full CUDA graphs enabled (Table~\ref{tab:vllm}), where standalone AR already runs at 195~tok/s on 4B and 120~tok/s on 8B, \dspruce{} ($B=8, N=64$) outperforms EAGLE-3, DSpark, DFlash, and \dspruce{} (chain) across every single one of the 32 benchmark--temperature--model settings.
At $T=0$, \dspruce{} reaches $6.56\times$ mean speedup ($\tau=10.53$, 1,280~tok/s) on 4B and $7.15\times$ ($\tau=10.78$, 858~tok/s) on 8B, corresponding to $+48\%$ and $+60\%$ gains over DFlash ($4.42\times$ and $4.46\times$) and $2.74\times$--$2.84\times$ the throughput of EAGLE-3 ($2.39\times$ and $2.52\times$).
At $T=1$, \dspruce{} maintains $5.10\times$ on 4B and $5.46\times$ on 8B ($+41\%$ and $+54\%$ over DFlash).

\begin{figure}[t]
\centering
\includegraphics[width=0.94\textwidth]{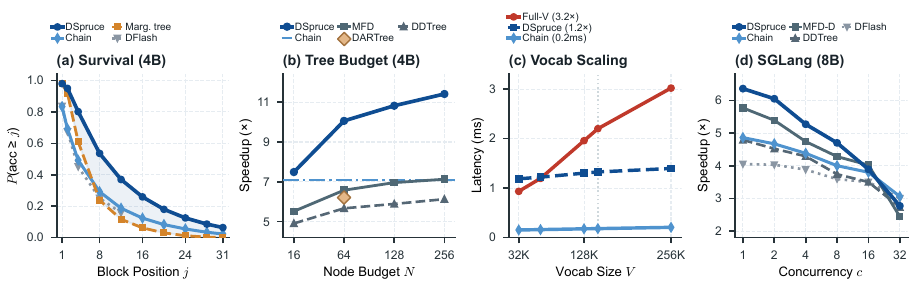}
\caption{Acceptance survival and scaling analysis (\emph{Chain}: \dspruce{} (chain)). (a)~Position-wise acceptance survival $P(\text{accepted}\ge j)$ across $K=31$ positions on Qwen3-4B ($T=0$). (b)~HF 8-benchmark mean speedup on Qwen3-4B ($T=0$) across node budgets $N\in\{16,64,128,256\}$. (c)~Per-round sequential/tree-build latency across vocabulary sizes $V\in[32\text{K},262\text{K}]$ ($K=31$, H100). (d)~Closed-loop SGLang speedup on Qwen3-8B ($T=0$) across concurrency $c\in\{1,\dots,32\}$.}
\label{fig:analysis}
\vspace{-9pt}
\end{figure}

\paragraph{SGLang batch-1 and multi-request concurrency.}
Tables~\ref{tab:sglang}--\ref{tab:sglang-q35} and Figure~\ref{fig:analysis}(d) evaluate \dspruce{} inside SGLang \citep{zheng2024sglang}, using bf16 at batch size 1 (matching MFD's protocol) and selecting each method's best bf16 or online FP8 draft configuration across closed-loop concurrency $c\in\{1,\dots,32\}$.
At batch size 1 in bf16, \dspruce{} ($N=63$) achieves the highest 8-benchmark mean speedup across all models and temperatures: $5.71\times$ ($T=0$) and $4.49\times$ ($T=1$) on 4B, and $6.53\times$ ($T=0$) and $5.13\times$ ($T=1$) on 8B, outperforming both 8-mode MFD ($5.08\times$ and $5.91\times$ at $T=0$) and distilled MFD-D without vocabulary pruning or mode-distillation retraining; on thinking-mode Qwen3.5-4B (Table~\ref{tab:sglang-q35}), \dspruce{} reaches $4.58\times$ ($\tau=10.73$), surpassing DForkTree ($3.50\times$) by $+31\%$ and DFlash ($3.36\times$) by $+36\%$ ($3.93\times$ vs.\ $3.14\times$ under DForkTree's non-thinking setup in Appendix~\ref{app:fulltables}).
Across closed-loop concurrency $c\in\{1,\dots,32\}$ at $T=0$, \dspruce{} leads all methods from $c=1$ to $c=16$ on 4B ($3.23\times$ vs.\ $3.22\times$ MFD-D at $c=16$) and from $c=1$ to $c=8$ on 8B.
At $c=32$, where custom-mask tree verification in FlashInfer saturates GPU compute across all tree methods, running the same checkpoint on SGLang's causal chain path ($L\in\{8,16\}$) makes \dspruce{} (chain) fastest overall on both 4B ($2.92\times$ vs.\ $2.70\times$ DFlash) and 8B ($3.06\times$, 7,974~tok/s against 2,606~tok/s session AR, vs.\ $3.00\times$ DFlash).

\subsection{Analysis and Ablations}
\label{sec:abl}
\paragraph{Branch conditioning, joint training, and block length ($K=15\to 31$).}
In Table~\ref{tab:ablation}(a) (Qwen3-4B, 8 benchmarks), dropping the recurrent head from the jointly trained $K=31$ backbone reduces chain $\tau$ from $7.38$ to $4.53$ ($4.40\times$; $\tau=4.67, 4.56\times$ on 8B; $\tau=4.38, 4.18\times$ on Qwen3.5-4B), showing that joint distillation specializes backbone features for serial disambiguation; at $K=15$ (64 prompts/benchmark; full suite in Table~\ref{tab:ablation}(a)), 2-epoch joint training also improves speedup over a 1-epoch frozen-backbone head from $6.07\times\to 6.53\times$ (chain; $6.87\times\to 8.13\times$ on GSM8K) and $8.68\times\to 9.35\times$ ($N{=}128$ tree; $9.83\times\to 11.36\times$ on GSM8K).
Disabling serial corrections in $N{=}128$ beam search drops speedup from $10.82\times$ to $6.61\times$ ($-39\%$, $\tau: 11.36\to 6.85$), below single-chain \dspruce{} ($7.10\times$).
Figure~\ref{fig:analysis}(a) shows why: both trees exceed $98\%$ survival at $j=1$, but the marginal tree falls below \dspruce{} (chain) by $j=8$ ($23.8\%$ vs.\ $29.2\%$), whereas \dspruce{} sustains $53.6\%$ at $j=8$, $25.9\%$ at $j=16$ ($4.2\times$ marginal), and $6.4\%$ at $j=31$.
Extending $K=15\to 31$ raises $N{=}128$ speedup from $9.52\times$ to $10.82\times$ ($+14\%$) and reaches $11.41\times$ at $N=256$.

\paragraph{Tree dimensions, vocabulary scaling, and shortlist support.}
In Figure~\ref{fig:analysis}(b), a 16-node \dspruce{} tree ($7.49\times$) already beats 256-node MFD ($7.13\times$); on 64 prompts/benchmark, widening $B=4\to 8$ adds $+8\%$ speedup at $N=256$ ($10.46\times\to 11.32\times$, $T=0$), while $B=16$ ($11.51\times$) saturates within $+1.7\%$ (Appendix~\ref{app:abl}).
In Table~\ref{tab:ablation}(b) and Figure~\ref{fig:analysis}(c), tree build takes $1.33$~ms for \dspruce{} at $V=152\text{K}$ vs.\ $3.18$~ms for DARTree, growing by only $1.18\times$ across $32\text{K}\to 262\text{K}$ ($8\times$ vocabulary) vs.\ $3.23\times$ ($0.93\to 3.02$~ms) for a full-vocabulary head ($\le 0.21$~ms in chain mode).
Sweeping shortlist $M\in\{16,32,64,128\}$ at $N=256$ (64 prompts/benchmark; Appendix~\ref{app:abl}) saturates by $M=64$ ($\tau=12.04$ vs.\ $11.95$ at $M=128$; $10.94$ at $M=16$); disabling off-shortlist selection changes greedy $\tau$ by $\le 0.01$ at $M\ge 64$ (mean $0.17$, max $0.54$ on LiveCodeBench at $M=16$), confirming that exact tail preservation mainly aids 513-bin distillation and calibrated tree scores (Lemma~\ref{lem:tail}).
Across all 113,906 rounds of the 8-benchmark $T\in\{0,1\}$ suite on Qwen3-4B ($N=64$, DARTree harness), \texttt{float64} tie-breaking gave zero disconnected nodes and zero differences vs.\ \texttt{float32}; under bf16 greedy verification, exact match with standalone AR is $34\%$--$37\%$ across all methods (DFlash $34\%$, MFD $36\%$, \dspruce{} $34\%$), diverging only at near-tie target logits ($\Delta\log p \le 0.25$~nats).

\section{Conclusion}
\label{sec:conclusion}
We presented \dspruce{}, a parallel block speculative decoding framework that restricts recurrent logit corrections to top-$M$ candidates while preserving an exact full-vocabulary distribution in $O(Mr)$ per-step complexity via parallel off-shortlist precomputation, and shares one backbone pass and tail statistics across branches to build and verify full-history conditional draft trees without retraining.
Across Qwen3-4B, Qwen3-8B, and thinking-mode Qwen3.5-4B in Transformers, vLLM, and SGLang, \dspruce{} reaches up to $11.41\times$ speedup while preventing deep-position acceptance collapse.
Limitations include inability to promote tokens outside $\mathcal{S}_j$, specialization of jointly trained backbones to the serial head, and custom-mask tree saturation at high concurrency ($c\ge 32$), where causal-chain switching is preferable.

\clearpage
\bibliographystyle{plainnat}
\bibliography{refs}

\clearpage
\appendix

\section{Proofs of Theoretical Results}
\label{app:proofs}

\paragraph{Proof of Lemma~\ref{lem:tail}.}
By Equation~\eqref{eq:corr}, the full-vocabulary log-normalizer equals $Z_j=\lse\bigl(\{b_j(v)+\Delta_j(v)\}_{v\in\mathcal{V}}\bigr)$.
Partitioning $\mathcal{V}$ into $\mathcal{S}_j$ and $\mathcal{V}\setminus\mathcal{S}_j$ and substituting $\Delta_j(v)=0$ for all $v\notin\mathcal{S}_j$ yields
\[
Z_j = \log\Biggl(\sum_{v\in\mathcal{S}_j} e^{b_j(v)+\Delta_j(v)} + \sum_{v\notin\mathcal{S}_j} e^{b_j(v)}\Biggr)
= \lse\Bigl(\{b_j(v)+\Delta_j(v)\}_{v\in\mathcal{S}_j},\,\ell_j\Bigr),
\]
where $\ell_j=\lse(\{b_j(v)\}_{v\notin\mathcal{S}_j})$ does not depend on $s_j$.
Taking logarithms in Equation~\eqref{eq:corr} gives $\log q_j(v)=b_j(v)+\Delta_j(v)-Z_j$.
For $v\notin\mathcal{S}_j$, $\log q_j(v)=b_j(v)-Z_j$ preserves the exact ordering of $b_j(v)$, so $v^{\mathrm{o}}_j=\argmax_{v\notin\mathcal{S}_j} b_j(v)$ maximizes $\log q_j(v)$ outside $\mathcal{S}_j$ for every $s_j$. \qed

\paragraph{Proof of Lemma~\ref{lem:treeconn}.}
Because $q_k$ is a valid probability distribution over $\mathcal{V}$, $\log q_k(y_k\mid x_{\le a},y_{<k})\le 0$ for every edge, implying $C(u)\le C(\mathrm{par}(u))$ for every candidate node $u$ and its parent $\mathrm{par}(u)$.
If $C(u)<C(\mathrm{par}(u))$, $\mathrm{par}(u)$ strictly outranks $u$; if $C(u)=C(\mathrm{par}(u))$, $\mathrm{depth}(\mathrm{par}(u))=\mathrm{depth}(u)-1<\mathrm{depth}(u)$, so shallow-first tie-breaking still ranks $\mathrm{par}(u)$ ahead of $u$.
Thus $u$ cannot enter the top-$N$ set without $\mathrm{par}(u)$, and induction on depth shows that all ancestors up to $x_a$ are included, forming a connected tree rooted at $x_a$. \qed

\paragraph{Proof of Proposition~\ref{prop:treeexact}.}
At each expanded parent $u$, Algorithm~\ref{alg:tree} selects top-$B$ distinct tokens from $\tilde{\mathcal{S}}_j$, so all children of $u$ carry distinct token labels and at most one child can match the target draw $x^\star_u$.
Conditioned on traversal reaching node $u$, $\mathrm{path}(u)$ equals the exact prefix committed so far in the current round, and the next token committed at step $\mathrm{depth}(u)+1$ is always $x^\star_u\sim p_T(\cdot\mid x_{\le a},\mathrm{path}(u))$: if a child $w$ matches $x^\star_u$, traversal commits $\mathrm{tok}(w)=x^\star_u$ and moves to $w$; otherwise traversal appends $x^\star_u$ and terminates.
Because reaching $u$ depends only on target draws at strictly shallower ancestors and draws across nodes are conditionally independent given the tree, every committed token has conditional law $p_T(\cdot\mid x_{\le a},\text{committed prefix})$, matching standalone autoregressive decoding under $p_T$ (and deterministic greedy argmax when $T=0$). \qed

\section{GPU Tree-Construction Kernel and Inference Runtimes}
\label{app:code}

\subsection{Fused Triton Tree-Construction Kernel}
Each depth of Algorithm~\ref{alg:tree} performs $B$ gated state updates in $\R^r$, a $B\times M\times r$ matrix product against $(E_{\mathrm{out}}U)[\mathcal{S}_j]$, and top-$B$ selection over $M+1$ candidates.
We fuse the entire $K=31$ depth loop into a single Triton kernel running on one thread block (CTA), keeping beam states in registers/scratch memory while streaming $(E_{\mathrm{out}}U)[\mathcal{S}_j]$ from GPU memory per depth and breaking exact logit ties toward higher base-logit rank.
Final top-$N$ selection over the $KB^2$ candidate pool uses double-precision keys $\mathrm{cand\_C}-\mathrm{depth}\cdot 10^{-6}$ (\texttt{float64}): for $|C|\ge 16$, \texttt{float32} spacing ($\approx 1.9\times 10^{-6}$) exceeds $10^{-6}$ and could tie a probability-1 child with its parent, whereas \texttt{float64} strictly separates parent and child keys and guarantees Lemma~\ref{lem:treeconn}.
The ancestor mask $A_{\mathrm{anc}}=\min(1,(I+A)^{32})$ is formed by five matrix squarings of $I+A$, and the entire builder is captured inside a single CUDA graph.

\subsection{GPU-Resident HF Runtime and Engine Integrations}
In our standalone GPU-resident HF decoder (\texttt{pipeg}), we eliminate host--device synchronization per round by keeping acceptance path walking and KV compaction, bucketed 5-layer backbone passes (context buckets 1024--8192 with fused KV and gate/up projections), and fused tree construction as three static-shape CUDA graphs, polling only the previous round's stopping flag asynchronously; in Table~\ref{tab:hfmain}, all methods run inside MFD's unified host loop for exact apples-to-apples timing against per-prompt AR.

\begin{figure}[htbp]
\centering
\includegraphics[width=\textwidth]{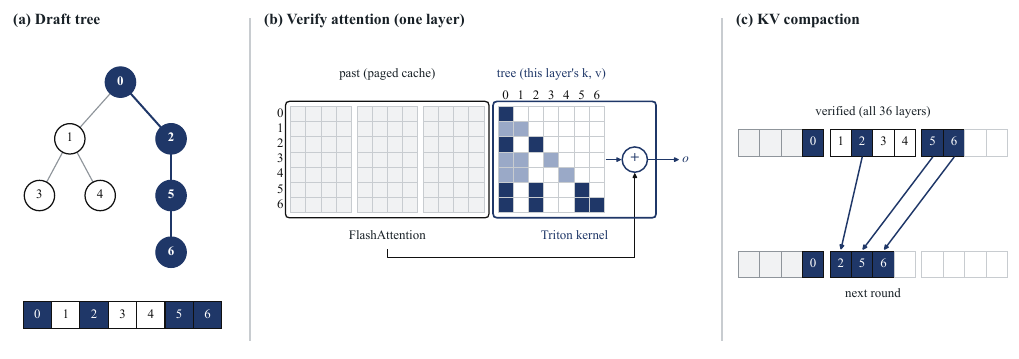}
\caption{\dspruce{} tree verification pipeline in vLLM CUDA-graph mode (7-node schematic; dark navy marks the accepted path). (a)~Depth-sorted draft tree tokens. (b)~Fused Triton kernel merging paged-prefix FlashAttention with masked tree self-attention via online LSE rescaling. (c)~Single-launch paged KV compaction across all target layers.}
\label{fig:vllm-verify}
\end{figure}

In vLLM~0.34 (\texttt{FULL\_AND\_PIECEWISE} CUDA graphs, Figure~\ref{fig:vllm-verify}), we extend the DFlash speculator to block size 32 ($K=31$, 65 verified tokens) by combining FlashAttention over the paged prefix cache with a Triton masked tree-attention + LSE-merge kernel across all 36 target layers and single-launch paged KV compaction.
For Qwen3.5-4B in HF, linear-attention Gated-DeltaNet layers verify trees via chunked tree recurrence (\texttt{block\_v=64}), matching standalone AR outputs token-for-token.
In SGLang~v0.5.22, we integrate the fused batched \dspruce{} tree builder directly into the draft CUDA graph alongside FlashInfer custom-mask verification (with bf16 drafting at batch 1 and optional online FP8 draft linear quantization during concurrency sweeps).

\FloatBarrier
\section{Complete Budget Sweeps and Per-Benchmark Engine Tables}
\label{app:fulltables}

\begin{table}[htbp]
\centering
\caption{Complete HF tree-budget sweep and MFD-100K reference on Qwen3-4B, Qwen3-8B ($N\in\{16,64,128,256\}$), and thinking-mode Qwen3.5-4B ($N\in\{64,128,256\}$ for \dspruce{}, $N{=}256$ for baselines; 8-benchmark mean speedup ($\times$) / mean $\tau$).}
\label{tab:app-budgets}
\scriptsize
\setlength{\tabcolsep}{3.0pt}
\resizebox{\textwidth}{!}{%
\begin{tabular}{llcccc|cccc|ccc}
\toprule
 & & \multicolumn{4}{c|}{Qwen3-4B (Speedup / $\tau$)} & \multicolumn{4}{c|}{Qwen3-8B (Speedup / $\tau$)} & \multicolumn{3}{c}{Qwen3.5-4B Thinking (Speedup / $\tau$)} \\
$T$ & Method & $N{=}16$ & $N{=}64$ & $N{=}128$ & $N{=}256$ & $N{=}16$ & $N{=}64$ & $N{=}128$ & $N{=}256$ & $N{=}64$ & $N{=}128$ & $N{=}256$ \\
\midrule
\multirow{4}{*}{0}
 & DDTree & 4.91 / 6.68 & 5.67 / 7.76 & 5.89 / 8.02 & 6.13 / 8.37 & 4.92 / 6.75 & 5.59 / 7.67 & 5.94 / 8.03 & 6.08 / 8.31 & --- & --- & 6.50 / 8.53 \\
 & MFD-100K & 5.26 / 7.37 & 6.18 / 8.67 & 6.48 / 9.05 & 6.71 / 9.42 & 5.32 / 7.45 & 6.26 / 8.77 & 6.66 / 9.19 & 6.80 / 9.51 & --- & --- & 7.29 / 9.84 \\
 & MFD & 5.52 / 7.72 & 6.58 / 9.23 & 6.96 / 9.71 & 7.13 / 10.01 & 5.61 / 7.85 & 6.67 / 9.34 & 7.08 / 9.75 & 7.20 / 10.07 & --- & --- & 7.65 / 10.32 \\
 & \textbf{\dspruce{}} & \textbf{7.49 / 7.79} & \textbf{10.06 / 10.59} & \textbf{10.82 / 11.36} & \textbf{11.41 / 12.03} & \textbf{7.60 / 7.87} & \textbf{10.19 / 10.66} & \textbf{11.41 / 11.74} & \textbf{11.20 / 12.19} & \textbf{10.08 / 10.71} & \textbf{11.08 / 11.74} & \textbf{11.24 / 12.26} \\
\midrule
\multirow{4}{*}{1}
 & DDTree & 4.19 / 5.68 & 4.82 / 6.56 & 5.03 / 6.82 & 5.24 / 7.21 & 4.09 / 5.59 & 4.70 / 6.44 & 5.00 / 6.76 & 5.14 / 7.10 & --- & --- & 4.70 / 6.25 \\
 & MFD-100K & 4.39 / 6.12 & 5.19 / 7.26 & 5.47 / 7.62 & 5.65 / 7.97 & 4.28 / 5.98 & 5.09 / 7.11 & 5.38 / 7.42 & 5.60 / 7.88 & --- & --- & 4.96 / 6.77 \\
 & MFD & 4.61 / 6.43 & 5.53 / 7.73 & 5.88 / 8.18 & 5.91 / 8.34 & 4.52 / 6.30 & 5.39 / 7.52 & 5.76 / 7.93 & 5.87 / 8.27 & --- & --- & 5.07 / 6.93 \\
 & \textbf{\dspruce{}} & \textbf{6.22 / 6.46} & \textbf{8.21 / 8.61} & \textbf{8.81 / 9.23} & \textbf{9.08 / 9.54} & \textbf{6.15 / 6.35} & \textbf{7.98 / 8.30} & \textbf{8.70 / 8.91} & \textbf{8.56 / 9.34} & \textbf{6.56 / 6.94} & \textbf{7.02 / 7.41} & \textbf{7.08 / 7.70} \\
\bottomrule
\end{tabular}%
}
\end{table}

\begin{table}[htbp]
\centering
\caption{Per-benchmark SGLang batch-1 decode speedup ($\times$) in bf16 on Qwen3-4B and Qwen3-8B at $T\in\{0,1\}$ (best budget $N\in\{31,63\}$ for tree methods, block length 32 for \dspruce{} (chain)).}
\label{tab:app-sglang}
\scriptsize
\setlength{\tabcolsep}{2.8pt}
\resizebox{\textwidth}{!}{%
\begin{tabular}{cclccccccccc}
\toprule
Model & $T$ & Method & GSM8K & MATH & AIME25 & HEval & MBPP & LCB & MT-B & Alpaca & \textbf{Avg.\ ($\tau$)} \\
\midrule
\multirow{12}{*}{4B}
 & \multirow{6}{*}{0}
   & DFlash & 4.08 & 4.90 & 4.69 & 4.19 & 3.73 & 4.67 & 2.12 & 1.84 & 3.78$\times$ (5.81) \\
 & & DDTree & 4.63 & 5.25 & 4.81 & 4.67 & 4.30 & 5.08 & 2.65 & 2.33 & 4.21$\times$ (7.63) \\
 & & MFD & 6.46 & 6.37 & 5.85 & 5.33 & 5.10 & 5.90 & 2.96 & 2.63 & 5.08$\times$ (9.24) \\
 & & MFD-D & 6.41 & 6.37 & 5.60 & 5.28 & 5.06 & 5.94 & 2.90 & 2.65 & 5.03$\times$ (9.25) \\
 & & \dspruce{} (chain) & 5.82 & 6.03 & 5.29 & 4.57 & 4.29 & 5.51 & 2.19 & 1.92 & 4.45$\times$ (7.41) \\
 & & \textbf{\dspruce{}} & \textbf{7.42} & \textbf{7.49} & \textbf{6.57} & \textbf{6.06} & \textbf{5.63} & \textbf{6.74} & \textbf{3.02} & \textbf{2.75} & \textbf{5.71$\times$} (\textbf{10.54}) \\
\cmidrule(l){2-12}
 & \multirow{6}{*}{1}
   & DFlash & 3.66 & 3.86 & 2.99 & 3.79 & 3.28 & 3.54 & 1.95 & 1.73 & 3.10$\times$ (4.79) \\
 & & DDTree & 4.19 & 4.31 & 3.51 & 4.21 & 3.89 & 3.92 & 2.41 & 2.17 & 3.58$\times$ (6.56) \\
 & & MFD & 5.62 & 4.86 & 3.93 & 4.74 & 4.50 & 4.50 & 2.71 & 2.44 & 4.16$\times$ (7.66) \\
 & & MFD-D & 5.52 & 4.86 & 3.77 & 4.67 & 4.41 & 4.35 & 2.64 & 2.46 & 4.09$\times$ (7.58) \\
 & & \dspruce{} (chain) & 4.64 & 4.18 & 3.04 & 3.96 & 3.70 & 3.77 & 1.98 & 1.77 & 3.38$\times$ (5.63) \\
 & & \textbf{\dspruce{}} & \textbf{5.97} & \textbf{5.54} & \textbf{3.97} & \textbf{5.41} & \textbf{4.79} & \textbf{4.92} & \textbf{2.80} & \textbf{2.50} & \textbf{4.49$\times$} (\textbf{8.37}) \\
\midrule
\multirow{12}{*}{8B}
 & \multirow{6}{*}{0}
   & DFlash & 4.60 & 5.62 & 4.90 & 4.55 & 4.15 & 4.73 & 2.27 & 2.00 & 4.10$\times$ (5.75) \\
 & & DDTree & 5.26 & 6.11 & 5.38 & 5.41 & 4.96 & 5.69 & 2.96 & 2.64 & 4.80$\times$ (7.59) \\
 & & MFD & 7.65 & 7.51 & 6.86 & 6.33 & 5.93 & 6.43 & 3.45 & 3.12 & 5.91$\times$ (9.23) \\
 & & MFD-D & 7.63 & 7.54 & 6.62 & 6.38 & 5.81 & 6.22 & \textbf{3.55} & 3.09 & 5.86$\times$ (9.17) \\
 & & \dspruce{} (chain) & 6.82 & 7.11 & 6.08 & 5.40 & 4.66 & 5.84 & 2.47 & 2.20 & 5.07$\times$ (7.49) \\
 & & \textbf{\dspruce{}} & \textbf{8.65} & \textbf{8.77} & \textbf{7.51} & \textbf{7.08} & \textbf{6.34} & \textbf{7.23} & 3.50 & \textbf{3.14} & \textbf{6.53$\times$} (\textbf{10.53}) \\
\cmidrule(l){2-12}
 & \multirow{6}{*}{1}
   & DFlash & 4.06 & 4.15 & 3.22 & 3.82 & 3.49 & 3.64 & 2.06 & 1.85 & 3.29$\times$ (4.62) \\
 & & DDTree & 4.79 & 4.88 & 3.93 & 4.63 & 4.33 & 4.69 & 2.65 & 2.40 & 4.04$\times$ (6.43) \\
 & & MFD & 6.40 & 5.67 & 4.42 & 5.17 & 4.97 & 5.06 & 3.02 & 2.76 & 4.68$\times$ (7.38) \\
 & & MFD-D & 6.45 & 5.68 & 4.40 & 5.23 & 5.03 & 5.16 & 3.01 & 2.80 & 4.72$\times$ (7.45) \\
 & & \dspruce{} (chain) & 5.40 & 4.59 & 3.22 & 4.19 & 3.85 & 4.28 & 2.22 & 1.98 & 3.72$\times$ (5.51) \\
 & & \textbf{\dspruce{}} & \textbf{7.27} & \textbf{6.20} & \textbf{4.81} & \textbf{5.88} & \textbf{5.32} & \textbf{5.64} & \textbf{3.11} & \textbf{2.83} & \textbf{5.13$\times$} (\textbf{8.36}) \\
\bottomrule
\end{tabular}%
}
\end{table}

\begin{table}[htbp]
\centering
\caption{Closed-loop SGLang concurrency speedup at $T=1$ over 320 mixed prompts on Qwen3-4B and Qwen3-8B (each method normalized by its own session's AR tok/s; at $T=0$ in Table~\ref{tab:sglang}, \dspruce{} session AR tok/s is 200, 374, 735, 1,371, 2,316, 3,568 on 4B and 122, 234, 457, 867, 1,479, 2,606 on 8B).}
\label{tab:app-sglang-t1}
\scriptsize
\setlength{\tabcolsep}{6.0pt}
\begin{tabular}{llcccccc}
\toprule
Model & Method & $c=1$ & $c=2$ & $c=4$ & $c=8$ & $c=16$ & $c=32$ \\
\midrule
\multirow{8}{*}{Qwen3-4B}
 & AR tok/s (baselines) & 198 & 378 & 723 & 1,354 & 2,423 & 3,726 \\
 & AR tok/s (\dspruce{}) & 198 & 378 & 723 & 1,320 & 2,415 & 3,898 \\
 & DFlash & 2.95$\times$ & 2.91$\times$ & 2.79$\times$ & 2.57$\times$ & 2.24$\times$ & \textbf{2.09$\times$} \\
 & DDTree & 3.40$\times$ & 3.23$\times$ & 3.02$\times$ & 2.66$\times$ & 2.19$\times$ & 1.69$\times$ \\
 & MFD & 3.85$\times$ & 3.62$\times$ & 3.19$\times$ & 2.54$\times$ & 2.01$\times$ & 1.48$\times$ \\
 & MFD-D & 3.78$\times$ & 3.58$\times$ & 3.11$\times$ & 2.83$\times$ & 2.33$\times$ & 1.78$\times$ \\
 & \dspruce{} (chain) & 3.21$\times$ & 3.13$\times$ & 2.99$\times$ & 2.82$\times$ & 2.28$\times$ & 2.00$\times$ \\
 & \textbf{\dspruce{}} & \textbf{4.19$\times$} & \textbf{3.93$\times$} & \textbf{3.51$\times$} & \textbf{3.03$\times$} & \textbf{2.46$\times$} & 1.75$\times$ \\
\midrule
\multirow{8}{*}{Qwen3-8B}
 & AR tok/s (baselines) & 121 & 234 & 455 & 872 & 1,586 & 2,586 \\
 & AR tok/s (\dspruce{}) & 121 & 234 & 456 & 874 & 1,462 & 2,729 \\
 & DFlash & 3.22$\times$ & 3.13$\times$ & 2.98$\times$ & 2.79$\times$ & 2.47$\times$ & \textbf{2.31$\times$} \\
 & DDTree & 3.96$\times$ & 3.69$\times$ & 3.42$\times$ & 3.00$\times$ & 2.58$\times$ & 1.96$\times$ \\
 & MFD & 4.47$\times$ & 4.13$\times$ & 3.63$\times$ & 2.97$\times$ & 2.29$\times$ & 1.60$\times$ \\
 & MFD-D & 4.48$\times$ & 4.12$\times$ & 3.63$\times$ & 3.21$\times$ & 2.79$\times$ & 1.96$\times$ \\
 & \dspruce{} (chain) & 3.45$\times$ & 3.37$\times$ & 3.18$\times$ & 2.98$\times$ & 2.90$\times$ & 2.17$\times$ \\
 & \textbf{\dspruce{}} & \textbf{4.75$\times$} & \textbf{4.55$\times$} & \textbf{4.13$\times$} & \textbf{3.37$\times$} & \textbf{3.08$\times$} & 2.02$\times$ \\
\bottomrule
\end{tabular}
\end{table}

\begin{table}[htbp]
\centering
\caption{SGLang batch-1 evaluation on Qwen3.5-4B under DForkTree's non-thinking protocol (thinking disabled, max 2048 tokens, bf16, $T=0$, 7 benchmarks; standalone AR is 205~tok/s; decode speedup ($\tau$)).}
\label{tab:app-sglang-q35-nt}
\scriptsize
\setlength{\tabcolsep}{3.1pt}
\resizebox{\textwidth}{!}{%
\begin{tabular}{lccccccc|c}
\toprule
Method & GSM8K & MATH & HEval & MBPP & LCB & MT-B & Alpaca & \textbf{Avg.\ ($\tau$)} \\
\midrule
DFlash (16) & 3.73 (7.1) & 3.92 (7.4) & 3.85 (7.3) & 3.22 (6.1) & 2.65 (5.0) & 1.91 (3.6) & 1.59 (3.0) & 2.98$\times$ (5.63) \\
DFlash (24) & 3.69 (7.4) & 3.91 (7.8) & 3.93 (7.9) & 3.12 (6.2) & 2.55 (5.1) & 1.82 (3.6) & 1.50 (3.0) & 2.93$\times$ (5.86) \\
DForkTree (31) & 3.87 (9.7) & 4.10 (10.2) & 4.16 (10.5) & 3.33 (8.4) & 2.80 (7.0) & 2.04 (5.1) & 1.67 (4.2) & 3.14$\times$ (7.85) \\
\dspruce{} (chain, 16) & 4.10 (7.9) & 4.10 (7.8) & 3.86 (7.4) & 3.10 (5.9) & 2.61 (5.0) & 1.93 (3.7) & 1.62 (3.1) & 3.04$\times$ (5.84) \\
\dspruce{} (chain, 32) & 4.08 (8.9) & 3.98 (8.6) & 3.82 (8.3) & 2.87 (6.2) & 2.39 (5.2) & 1.73 (3.8) & 1.44 (3.1) & 2.90$\times$ (6.30) \\
\dspruce{} (31) & \textbf{5.28} (11.5) & 5.08 (10.9) & 4.95 (10.8) & 3.82 (8.2) & \textbf{3.48} (7.5) & \textbf{2.49} (5.3) & \textbf{2.05} (4.4) & 3.88$\times$ (8.36) \\
\textbf{\dspruce{} (63)} & 5.27 (\textbf{12.5}) & \textbf{5.14} (\textbf{12.0}) & \textbf{5.14} (\textbf{12.2}) & \textbf{4.01} (\textbf{9.4}) & 3.45 (\textbf{8.1}) & 2.47 (\textbf{5.8}) & 2.04 (\textbf{4.8}) & \textbf{3.93$\times$} (\textbf{9.25}) \\
\bottomrule
\end{tabular}%
}
\end{table}

\FloatBarrier
\section{Detailed Ablation Tables, Hyperparameters, and Qualitative Traces}
\label{app:abl}
\label{app:repro}
Tables~\ref{tab:app-survival}--\ref{tab:app-ex} report position-wise acceptance survival probabilities, vocabulary-size latency scaling, progressive vLLM builder speedups, beam-width and shortlist-size ablations, full training hyperparameters, and qualitative branch-pivot examples.

\begin{table}[htbp]
\centering
\caption{Position-wise acceptance survival rate $P(\text{accepted}\ge j)$ across 8 benchmarks (macro average, round-weighted, $K=31$).}
\label{tab:app-survival}
\scriptsize
\resizebox{\textwidth}{!}{%
\begin{tabular}{llcccccccccc}
\toprule
Model ($T$) & Method & $j{=}1$ & $j{=}2$ & $j{=}4$ & $j{=}8$ & $j{=}12$ & $j{=}16$ & $j{=}20$ & $j{=}24$ & $j{=}28$ & $j{=}31$ \\
\midrule
\multirow{4}{*}{4B ($T{=}0$)}
 & DFlash ($K{=}15$) & 0.837 & 0.674 & 0.451 & 0.251 & 0.158 & 0.000 & 0.000 & 0.000 & 0.000 & 0.000 \\
 & Marginal tree ($N{=}128$) & \textbf{0.982} & 0.920 & 0.610 & 0.238 & 0.117 & 0.062 & 0.030 & 0.012 & 0.003 & 0.000 \\
 & \dspruce{} (chain, $K{=}31$) & 0.834 & 0.693 & 0.493 & 0.292 & 0.187 & 0.124 & 0.083 & 0.055 & 0.034 & 0.023 \\
 & \textbf{\dspruce{} ($N{=}256$)} & 0.980 & \textbf{0.950} & \textbf{0.802} & \textbf{0.536} & \textbf{0.370} & \textbf{0.259} & \textbf{0.180} & \textbf{0.125} & \textbf{0.086} & \textbf{0.064} \\
\midrule
\multirow{3}{*}{8B ($T{=}0$)}
 & DFlash ($K{=}15$) & 0.837 & 0.674 & 0.448 & 0.248 & 0.151 & 0.000 & 0.000 & 0.000 & 0.000 & 0.000 \\
 & \dspruce{} (chain, $K{=}31$) & 0.835 & 0.697 & 0.499 & 0.297 & 0.193 & 0.130 & 0.087 & 0.057 & 0.037 & 0.026 \\
 & \textbf{\dspruce{} ($N{=}128$)} & \textbf{0.979} & \textbf{0.945} & \textbf{0.795} & \textbf{0.522} & \textbf{0.357} & \textbf{0.247} & \textbf{0.170} & \textbf{0.117} & \textbf{0.078} & \textbf{0.057} \\
\bottomrule
\end{tabular}%
}
\end{table}

\begin{table}[htbp]
\centering
\caption{Vocabulary-size latency scaling ($\mu$s / round on H100, $K=31, r=256, M=128$, source data for Figure~\ref{fig:analysis}(c)) and progressive vLLM tree-builder kernel optimizations ($N=64$, 8-benchmark mean over the first 64 prompts per benchmark on Qwen3-4B, $T=0$).}
\label{tab:app-vocab}
\scriptsize
\begin{minipage}[t]{0.55\textwidth}
\centering
\resizebox{\textwidth}{!}{%
\begin{tabular}{rcccc}
\toprule
Vocab $V$ & Argmax & Full-Vocab & \dspruce{} Tree & \textbf{\dspruce{} Chain} \\
\midrule
32,768  &  9.9 &   934.5 & 1,187.8 & \textbf{154.0} \\
65,536  & 16.0 & 1,195.7 & 1,221.2 & \textbf{161.5} \\
131,072 & 14.6 & 1,957.3 & 1,302.1 & \textbf{177.4} \\
151,936 & 16.6 & 2,199.6 & 1,325.9 & \textbf{181.3} \\
262,144 & 20.4 & 3,020.8 & 1,396.6 & \textbf{207.2} \\
\midrule
256K/32K & 2.06$\times$ & 3.23$\times$ & \textbf{1.18$\times$} & \textbf{1.35$\times$} \\
\bottomrule
\end{tabular}%
}
\end{minipage}\hfill
\begin{minipage}[t]{0.42\textwidth}
\centering
\resizebox{\textwidth}{!}{%
\begin{tabular}{lcc}
\toprule
vLLM Builder Stage & 8-Bench Avg. & Mean $\tau$ \\
\midrule
v1 (baseline graph) & 5.93$\times$ & 10.66 \\
v3 (precomp.\ hoisted) & 6.04$\times$ & 10.66 \\
v4 (single-CTA beam) & 6.61$\times$ & 10.68 \\
\textbf{v5 (fused top-$M$+LSE)} & \textbf{6.67$\times$} & \textbf{10.68} \\
\bottomrule
\end{tabular}%
}
\end{minipage}
\end{table}

\begin{table}[htbp]
\centering
\caption{Beam-width ($B\in\{4,8,16\}$ across budgets $N\in\{16,64,128,256\}$, left) and inference shortlist-size ($M\in\{16,32,64,128\}$ at $N=256, B=8$, with and without off-shortlist selection, right) ablations in HF on Qwen3-4B (8-benchmark mean speedup ($\times$) / mean $\tau$ over the first 64 prompts per benchmark). Left and right panels are measured in two separate runs, so the shared setting ($B{=}8, N{=}256, M{=}128$) reflects per-run AR timing variance at $T{=}0$ and independent sampling draws at $T{=}1$.}
\label{tab:app-beam-shortlist}
\scriptsize
\begin{minipage}[t]{0.55\textwidth}
\centering
\resizebox{\textwidth}{!}{%
\begin{tabular}{llcccc}
\toprule
$T$ & Beam $B$ & $N{=}16$ & $N{=}64$ & $N{=}128$ & $N{=}256$ \\
\midrule
\multirow{3}{*}{0}
 & $B{=}4$ & 7.50 / 7.83 & 9.93 / 10.48 & 10.35 / 10.89 & 10.46 / 11.02 \\
 & $B{=}8$ & 7.55 / 7.88 & \textbf{10.19 / 10.77} & 10.81 / 11.39 & 11.32 / 11.95 \\
 & $B{=}16$ & \textbf{7.57 / 7.89} & 10.04 / 10.59 & \textbf{10.87 / 11.45} & \textbf{11.51 / 12.15} \\
\midrule
\multirow{3}{*}{1}
 & $B{=}4$ & \textbf{6.35 / 6.62} & 7.86 / 8.30 & 8.43 / 8.90 & 8.45 / 8.90 \\
 & $B{=}8$ & 6.25 / 6.51 & 8.05 / 8.49 & 8.71 / 9.20 & 9.20 / 9.70 \\
 & $B{=}16$ & 6.32 / 6.60 & \textbf{8.26 / 8.71} & \textbf{8.92 / 9.40} & \textbf{9.38 / 9.90} \\
\bottomrule
\end{tabular}%
}
\end{minipage}\hfill
\begin{minipage}[t]{0.43\textwidth}
\centering
\resizebox{\textwidth}{!}{%
\begin{tabular}{lcc|cc}
\toprule
 & \multicolumn{2}{c|}{$T=0$ ($N{=}256$)} & \multicolumn{2}{c}{$T=1$ ($N{=}256$)} \\
Shortlist $M$ & With tail & No off-SL & With tail & No off-SL \\
\midrule
$M{=}128$ & 11.15 / 11.95 & 11.15 / 11.95 & \textbf{9.25 / 9.89} & \textbf{9.16 / 9.79} \\
$M{=}64$  & \textbf{11.25 / 12.04} & \textbf{11.24 / 12.05} & 9.16 / 9.79 & 9.15 / 9.79 \\
$M{=}32$  & 10.77 / 11.51 & 10.71 / 11.45 & 8.89 / 9.51 & 8.90 / 9.50 \\
$M{=}16$  & 10.24 / 10.94 & 10.09 / 10.77 & 8.43 / 9.00 & 8.42 / 8.97 \\
\bottomrule
\end{tabular}%
}
\end{minipage}
\end{table}

\makeatletter\setlength{\@fptop}{0pt}\setlength{\@fpsep}{14pt}\makeatother
\begin{table}[!t]
\centering
\caption{Training and evaluation hyperparameters for \dspruce{} ($K=31$).}
\label{tab:app-hp}
\footnotesize
\begin{tabular}{@{}>{\raggedright\arraybackslash}p{0.23\textwidth}>{\raggedright\arraybackslash}p{0.73\textwidth}@{}}
\toprule
Item & Configuration \\
\midrule
Target models & \texttt{Qwen/Qwen3-4B}, \texttt{Qwen/Qwen3-8B} (\texttt{thinking=False}, max 2048 new tokens); \texttt{Qwen/Qwen3.5-4B} (\texttt{thinking=True}, max 4096 new tokens). \\
Backbone \& serial head & DFlash parallel block backbone (5 layers / 5 target layers on Qwen3; 6 layers / 8 target layers on Qwen3.5), block size 32 ($K=31$), state dimension $r=256$, shortlist $M=128$, zero-initialized $U$, RMS-normalized $\bar c(v)$. \\
\dspruce{} inference & Beam width $B=8$; HF budgets $N\in\{16,64,128,256\}$; vLLM $N=64$; SGLang batch-1 bf16 $N\in\{31,63\}$, concurrency sweep bf16/online FP8 $N\in\{7,15,31,63\}$, chain widths $L\in\{8,16,32\}$. \\
Training \& loss & 1.42M target-regenerated Open-PerfectBlend dialogues, 2 epochs, 513-bin KL distillation ($\gamma=14$), AdamW (backbone LR $10^{-4}$, head LR $6\times10^{-4}$). \\
Software \& GPU & Single NVIDIA H100 96GB; HF (PyTorch 2.13.0, Transformers 5.12.1), vLLM 0.34.0, SGLang 0.5.22 + FlashInfer. \\
\bottomrule
\end{tabular}
\end{table}

\begin{table}[!t]
\centering
\caption{Qualitative GSM8K branch-pivot traces on Qwen3-4B ($T=0$), showing rounds where target verification rejects greedy top-1 and accepts an alternative conditional branch drafted by \dspruce{}.}
\label{tab:app-ex}
\footnotesize
\begin{tabular}{@{}>{\raggedright\arraybackslash}p{0.24\textwidth}>{\raggedright\arraybackslash}p{0.21\textwidth}>{\raggedright\arraybackslash}p{0.49\textwidth}@{}}
\toprule
Trace (Pivot Depth, Accepted) & Rejected Top-1 $\to$ Accepted & Accepted Prefix Excerpt \\
\midrule
Ex.\ 1 (depth 3, 15/15 tokens) & \texttt{" this"} $\to$ \texttt{" down"} & \texttt{"'s break \textbf{down} the problem step by step.\textbackslash n\textbackslash n{-}{-}{-}\textbackslash n\textbackslash n\#\#\# **Step 1"} \\
Ex.\ 2 (depth 2, 8/15 tokens)  & \texttt{"We"} $\to$ \texttt{"Since"} & \texttt{"\textbackslash n\textbackslash n\textbf{Since} there are 7 more dah"} \\
Ex.\ 3 (depth 8, 14/15 tokens) & \texttt{" Add"} $\to$ \texttt{" Find"} & \texttt{"\textbackslash n\textbackslash n{-}{-}{-}\textbackslash n\textbackslash n\#\#\# Step 2:\textbf{ Find} the total number of flowers\textbackslash n\textbackslash n"} \\
\bottomrule
\end{tabular}
\end{table}

\end{document}